%% file: sn-article.tex
\documentclass[pdflatex,sn-nature]{sn-jnl}

\usepackage{graphicx}%
\usepackage{multirow}%
\usepackage{amsmath,amssymb,amsfonts}%
\usepackage{amsthm}%
\usepackage{mathrsfs}%
\usepackage[title]{appendix}%
\usepackage{xcolor}%
\usepackage{textcomp}%
\usepackage{manyfoot}%
\usepackage{booktabs}%
\usepackage{algorithm}%
\usepackage{algorithmicx}%
\usepackage{algpseudocode}%
\usepackage{listings}%
\usepackage{comment}
\usepackage{multirow}
\usepackage{tabularx}
\usepackage{makecell}
\usepackage{algorithm}
\usepackage{multirow}
\usepackage{setspace}
\usepackage{subcaption} 

\usepackage{ifthen} 
\usepackage[table]{xcolor}
\usepackage{longtable}
\usepackage{float}

\theoremstyle{thmstyleone}%
\theoremstyle{thmstyletwo}%

\theoremstyle{thmstylethree}%

\makeatletter
\renewcommand{\@maketitle}{\newpage\null%
    \if@remarkboxon\vbox to 0pt{\vspace*{-78pt}\hspace*{-18pt}\FMremark}\else\vskip21pt\fi
    \hsize\textwidth\parindent0pt
    {\hbox to \textwidth{{\Artcatfont\ArtType\hfill}\par}}
    \ifx\@title\empty\else%
        \removelastskip\vskip20pt\nointerlineskip%
        {\Titlefont\@title\par}
    \fi%
    \ifx\@subtitle\empty\else%
        \vskip9pt%
        {{\SubTitlefont\@subtitle\par}}
    \fi%
    \ifnum\aucount>0
        \global\punctcount\aucount%
        \vskip20pt%
        \artauthors\par
        {\vskip7pt\addressfont\auaddress\par
   \removelastskip\vskip24pt%
  \ifnum\emailcnt>0\relax%
           \ifx\corrauthemail\@empty\else{\ifnum\aucount>1*\fi}%
      Corresponding author(s). E-mail(s): \corrauthemail\par\fi%
     \ifx\authemail\@empty\else Contributing authors:\ \authemail\fi%
        \fi%
        \ifequalcont{\par$^{\dagger}$\@equalconttext\par}\fi%
   \removelastskip\vskip24pt%
        \ifpresentaddress{\par\@presentaddresstext\par}\fi%
  }
      \fi%
      \clearpage 
      {\printabstract\par}%
      {\printkeywords\par}%
      \ifx\@pacs\empty\else%
       \loop\ifnum\PacsCount>0%
          \csname\romannumeral\PacsTmpCnt StorePacsTxt\endcsname\par%
          \StepDownCounter{\PacsCount}%
          \StepUpCounter{\PacsTmpCnt}%
       \repeat%
    \fi%
    \removelastskip\vskip36pt\vskip0pt}%
\makeatother

\begin{document}


\title[Article Title]{Predicting Individual Decision-Making Via In-Context Learning}




\author[1,3]{\fnm{Ruxi} \sur{Gu}}

\author*[2,3]{\fnm{Yi-Long} \sur{Lu}}\email{luyilong@pku.edu.cn}

\author[4,5,6,7]{\fnm{Hang} \sur{Zhang}}

\author[8,3]{\fnm{Yizhou} \sur{Wang}}

\author[2]{\fnm{Zilei} \sur{Wang}}

\author*[9,3]{\fnm{Wei} \sur{Wang}}\email{wangwei@ustb.edu.cn}

\affil[1]{\orgdiv{Department of Automation}, \orgname{University of Science and Technology of China}, \orgaddress{\city{Hefei}, \country{China}}}

\affil[2]{\orgdiv{School of Psychology}, \orgname{Central China Normal University}, \orgaddress{\city{Wuhan}, \country{China}}}

\affil[3]{\orgdiv{State Key Laboratory of General Artificial Intelligence}, \orgname{BIGAI}, \orgaddress{\city{Beijing}, \country{China}}}

\affil[4]{\orgdiv{School of Psychological and Cognitive Sciences and Beijing Key Laboratory of Behavior and Mental Health}, \orgname{Peking University}, \orgaddress{\city{Beijing}, \country{China}}}

\affil[5]{\orgdiv{Peking-Tsinghua Center for Life Sciences}, \orgname{Peking University}, \orgaddress{\city{Beijing}, \country{China}}}

\affil[6]{\orgdiv{PKU-IDG/McGovern Institute for Brain Research}, \orgname{Peking University}, \orgaddress{\city{Beijing}, \country{China}}}

\affil[7]{\orgdiv{Key Laboratory of Machine Perception (Ministry of Education)}, \orgname{Peking University}, \orgaddress{\city{Beijing}, \country{China}}}

\affil[8]{\orgdiv{School of Computer Science, Inst. for Artificial
Intelligence}, \orgname{Peking University}, \orgaddress{\city{Beijing}, \country{China}}}

\affil[9]{\orgdiv{School of Computer and Communication Engineering}, \orgname{University of Science and Technology Beijing}, \orgaddress{\city{Beijing}, \country{China}}}

\abstract{Human decision-making encompasses a wide spectrum—from routine choices to high-stakes decisions—often modeled as risky gambles with probabilistic payoffs.
Empirical studies show that individuals’ choices frequently diverge from the objective optimum, highlighting the importance of modeling subjective beliefs in risky decision-making. 
Existing psychological models are often limited by pre-defined functional forms, while machine learning approaches often focus on population-level predictions and struggle with individual-level generalization.
Here, we introduce PsyPFN, a meta-learned model designed to predict individual risky decisions. 
By leveraging large-scale synthetic datasets to acquire 
diverse decision-making behaviors, PsyPFN constructs individual decision models via in-context learning. We demonstrate that PsyPFN achieves superior predictive accuracy for unseen individuals using only a small number of individual's historical data. Notably, the model autonomously recovers behavioral signatures consistent with established empirical findings, thereby reconciling the robust predictive power of deep learning with the interpretability of cognitive modeling.
}




\maketitle
\section*{Significance Statement}
Risky choices shape financial and policy decisions. However, predicting how individuals make decisions under risk is challenging because human behavior varies widely. We introduce PsyPFN, a meta-learned framework that reframes individualized decision modeling as an in-context inference problem over a learned prior space of cognitive strategies. By leveraging large-scale synthetic behavioral priors, PsyPFN accurately predicts a new individual’s risky choices from limited observations without subject-specific retraining. Crucially, the model autonomously recovers structured psychophysical patterns that align with human decision science. This work demonstrates that synthetic prior spaces can approximate cognitive diversity, bridging machine learning and behavioral science to offer a scalable methodology for personalized modeling.

\input{1_introduction}
\input{3_results_new}

\input{discussion_new}

\input{6_conclusion}

\input{7_methods}

\backmatter








\subsection*{Data availability}

The two datasets used in this research, HAB22 and Lu2025, had been published prior to this study. HAB22 is available at \href{https://osf.io/vw2su/}{https://osf.io/vw2su/}, Lu2025 is available at \href{https://osf.io/rhs4z/}{https://osf.io/rhs4z/}.

Our proposed dataset, Psy2025 is available at \href{https://github.com/guruxi/PsyPFN}{https://github.com/guruxi/ PsyPFN}. This site also provides the format-aligned HAB22 and Lu2025 datasets.

\subsection*{Code availability}

Our code is available at \href{https://github.com/guruxi/PsyPFN}{https://github.com/guruxi/PsyPFN}. For human study, The user interface for experiment participants is available at \href{https://decision-human-study.3064419065.workers.dev/}{https://decision-human-study.3064419065.workers.dev/}.

\backmatter

\bmhead{Conflict of interest}
The authors declare no competing interests.

\bmhead{Author contribution}$~$

\noindent Y.-L.L. and W.W. conceived the project. \\
R.G. and Y.-L.L. designed the methodology and the synthetic data framework. \\
R.G. implemented the computational model, conducted the large-scale training, and performed the validation experiments. \\
R.G. and Y.-L.L. curated the data, analyzed the results, and visualized the findings. \\
H.Z. and Y.W. provided conceptual advice on validation and result interpretation.\\
W.W. and Y.-L.L. supervised the project, with W.W. providing computational resources. \\
Y.-L.L. and R.G. wrote the manuscript. W.W. revised the manuscript. \\
All authors reviewed and approved the final version.

\newpage

\begin{appendices}
\input{8_appendix_simple}

\end{appendices}

\clearpage
\bibliography{sn-bibliography}

\end{document}

%% file: 1_introduction.tex
\section{Introduction}\label{sec1}

Understanding how individuals make decisions under risk is a central task of cognitive science, behavioral economics, and decision theory \citep{kai1979prospect, tversky1992advances, bernoulli1738specimen}. While extensive research has successfully characterized systematic patterns at the population level, many critical real-world applications—from personalized financial advice to precise behavioral interventions—require us to infer an individual's subjective belief and preference from extremely limited samples of decision choices. However, a method that is both reliable in sparse-data settings and capable of producing psychologically interpretable inferences remains an open challenge.

Classic behavioral theories, such as Prospect Theory (PT) and its cumulative version (CPT), have provided powerful explanations for systematic biases by positing components like value functions and probability weighting functions \citep{edwards1955prediction,birnbaum2008new,tversky1992advances, kai1979prospect}. Yet, these models are typically constrained by fixed parametric forms (e.g., the Prelec or Tversky-Kahneman weighting functions \citep{prelec1998probability, tversky1992advances}). 
This inherent structural rigidity limits their capacity to capture the full spectrum of heterogeneity in human behavior. Individuals may follow different distortion patterns or cognitive strategies that may not be well captured by a single parametric family \citep{birnbaum2008new, glimcher2022efficiently}. 
Crucially, overcoming this limitation by fitting more flexible, high-dimensional models is hindered by a practical bottleneck: collecting the requisite large-scale data from a single individual is typically infeasible. Consequently, we lack a modeling paradigm that retains psychological grounding while offering the flexibility to represent this rich individual diversity under typical conditions of data sparsity.

In recent years, machine learning (ML) has shown powerful capabilities in predicting human behavior \citep{hartford2016deep}. Previous models, such as BEAST-GB and $\textrm{NN}_\textrm{peterson}$\citep{plonsky2025predicting, peterson2021using, bourgin2019cognitive}, have successfully demonstrated how integrating psychological theory with machine learning can achieve state-of-the-art accuracy in forecasting aggregate human preferences.
However, these approaches predominantly focus on population-level predictions, such as average choice proportions. This focus on the ``average'' human, while successful for aggregate statistics, masks the vast heterogeneity central to decision-making.
As a result, these models often face challenges in generalizing to the individual level. This limitation is exacerbated by the data-sparse nature of behavioral research, where acquiring sufficient samples to train data-hungry models for a single participant is rarely possible. In these few-shot settings, purely data-driven methods often lack the specific psychological inductive biases needed to infer a person's latent decision processes, leading to overfitting. Furthermore, training a unique model for every individual is practically intractable, being both statistically infeasible due to data sparsity and computationally prohibitive.

To bridge this twofold gap, we propose a computational framework that integrates rich psychological priors with the power of in-context learning. First, we construct a large-scale synthetic dataset comprising 6000 diverse ``individual-decision'' profiles, grounded in the hypothesis space of established psychological models (e.g., CPT, Minimax heuristic) and their variations. Collectively, these profiles span nearly 20000 distinct gambles and over two million simulated choices. We use this vast repository of possible human policies to train the \textbf{Psy}chological \textbf{P}rior-data \textbf{F}itted \textbf{N}etwork (\textbf{PsyPFN}). Built upon the Transformer-based architecture of TabPFN (a general-purpose tabular foundation model)\citep{hollmann2025accurate}, PsyPFN is specialized to internalize the domain-specific psychological priors embedded in our synthetic data.
Specifically, we adopt a meta-learning paradigm \citep{thrun1998learning, binz2024meta, finn2017model, garg2022can}, where the model treats the prediction of each synthetic individual's policy as a distinct learning task. Unlike traditional approaches, PsyPFN requires no re-training or fine-tuning for new individuals. Instead, it utilizes the encoded psychological priors over diverse decision patterns to enable rapid personalization, conditioning on an individual's few-shot examples to yield instant predictions.

To determine whether these synthetically learned decision patterns effectively generalize to real human behavior, we validate PsyPFN on a comprehensive suite of independent human decision-making datasets without any further training.
First, we utilize two previously published datasets, HAB22 \citep{plonsky2025predicting, he2022wisdom} and Lu2025 \citep{lu2025exploring}, which collectively span eight distinct studies with 679 participants and 82900 trials. These datasets represent distinct sampling regimes: HAB22 provides 46 to 150 trials per person, whereas Lu2025 includes 835 to 1025 trials per person. The long sequences in Lu2025 allow for the direct estimation of each participant's certainty equivalents from behavior, serving as a testbed to assess model characteristics. Second, we evaluate PsyPFN on our own preregistered experiment, Psy2025 ($N_{\mathrm{subject}}=200$), which contains 10000 trials in total with 50 trials per subject. Together, these nine studies cover diverse sampling regimes, creating a rigorous testbed for assessing individual-level prediction. 

Across all datasets, PsyPFN achieves state-of-the-art predictive accuracy and substantially outperforms both traditional psychological models and machine learning baselines at the individual level. Crucially, its probabilistic outputs allow us to reconstruct individual-level psychological curves and estimate each participant's certainty equivalents from sparse observations. The estimated certainty equivalent curves demonstrate that PsyPFN captures classic decision patterns such as the overweighting of rare events and the underweighting of common ones \citep{gonzalez1999shape, tversky1992advances, prelec1998probability}. Moreover, it reflects more nuanced interactions between probability and outcome magnitude, aligning with decades of empirical work \citep{weber2005playing, prelec1991decision, lu2025exploring}. Beyond behavioral outputs, probing the model's high-dimensional embeddings reveals that PsyPFN spontaneously separates distinct decision strategies without explicit supervision. This demonstrates that our approach is not merely a more accurate predictor, but can serve as a scientific tool for reconstructing and exploring individual decision behaviors.


%% file: 3_results_new.tex
\begin{figure}[t]
\centering
\includegraphics[width=1.0\textwidth]{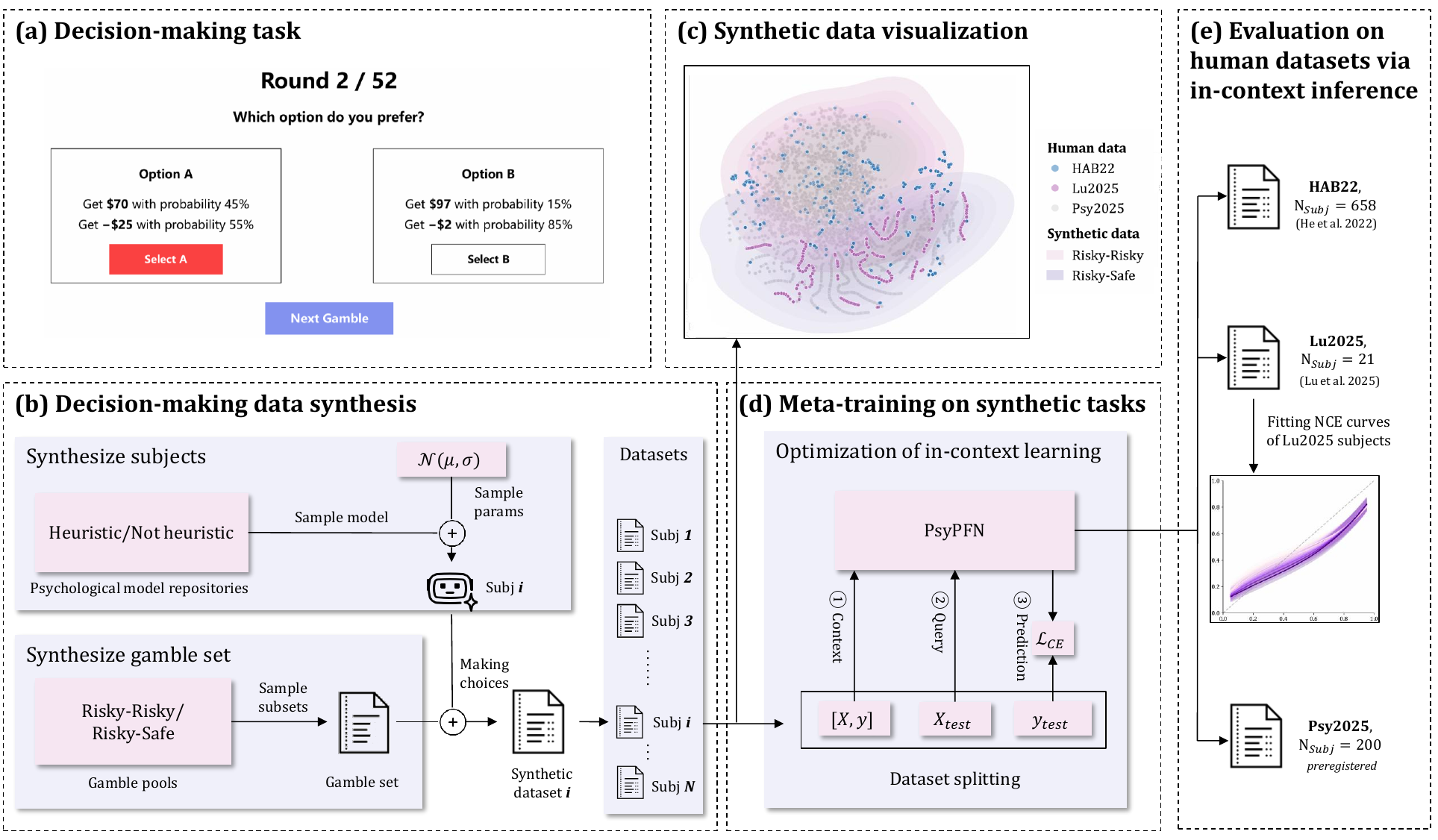}
\caption{\textbf{Overview of the PsyPFN framework.} \textbf{a,} In individual decision-making tasks, subjects engage in a series of trials, selecting the option they consider preferable among the two presented gambles in each trial. \textbf{b,} Decision data for PsyPFN training is synthesized through a two-stage process, involving the generation of gamble sets and virtual subject choices generated from psychological models. \textbf{c,} T-SNE visualization confirms that this synthetic gamble space (blue/pink) effectively covers the distribution of human experiments, ensuring valid transfer. \textbf{d,} Meta-training on synthetic tasks. PsyPFN processes a sequence of past trials (Context) and a new gamble (Query) using a Transformer-based architecture. The model is trained to minimize prediction error on the query given the context, thereby learning to simulate in-context learning. \textbf{e,} Evaluation via in-context inference. The trained PsyPFN is evaluated on three empirical human datasets: HAB22, Lu2025, and our newly collected Psy2025. During this stage, the model predicts individual choices without updating model weights, effectively performing inference conditioned on the history. For Lu2025, we assess alignment with human decision patterns via normalized certainty equivalent (NCE) curve fitting.}\label{whole_framework}
\end{figure}

\section{Results}

\subsection{A framework for in-context learning of risk-decision policies}

Characterizing individual decision-making strategies typically requires substantial data to reliably estimate parameters for psychological models (e.g., Prospect Theory) or to train machine learning models. To overcome the data scarcity inherent in human behavioral experiments, we develop PsyPFN, a meta-learned model for binary risk decision-making designed to infer decision policies directly from a brief history of choices via in-context learning. 

As illustrated in Fig.~\ref{whole_framework}, PsyPFN treats decision prediction not as an iterative optimization problem, but as a sequence inference task. The model receives a \emph{context}—a short sequence of an individual's past gambles and choices—and a \emph{query} gamble pair. In a single forward pass, it outputs the probability of the individual choosing the risky option, effectively approximating Bayesian inference by updating its internal belief state based on the provided context.

Crucially, to equip the model with a broad, generalizable prior over decision behaviors, PsyPFN is trained exclusively on a large-scale synthetic decision corpus (Fig.~\hyperref[whole_framework]{\ref*{whole_framework}b,c}). We synthesize millions of decision trials by simulating virtual subjects derived from a diverse repository of psychological theories, ranging from rational expected utility maximization and CPT to heuristic strategies such as Minimax and Priority Heuristics. These virtual subjects interact with a wide variety of gamble structures (Fig.~\hyperref[whole_framework]{\ref*{whole_framework}a}), including both random risky-risky gambles and risky-safe pairs.

This training paradigm forces PsyPFN to learn a ``meta-model'' of decision-making. Instead of memorizing specific choices, it learns to identify the latent behavioral profile of a decision-maker from sparse observations and applies that understanding to predict behavior on unseen gambles. By relying on synthetic priors, the model avoids overfitting to the particularities and individual-level variations embedded in any single human dataset, thereby achieving robust few-shot generalization to real-world behavior. Notably, unlike population-level models that predict aggregate choice rates where individual noise is averaged out, PsyPFN targets individual binary choices, which inherently carry high irreducible aleatoric uncertainty.

\subsection{Accurate individual choice prediction across diverse experimental paradigms}

\begin{figure}[t]
\centering
\includegraphics[width=1.0\textwidth]{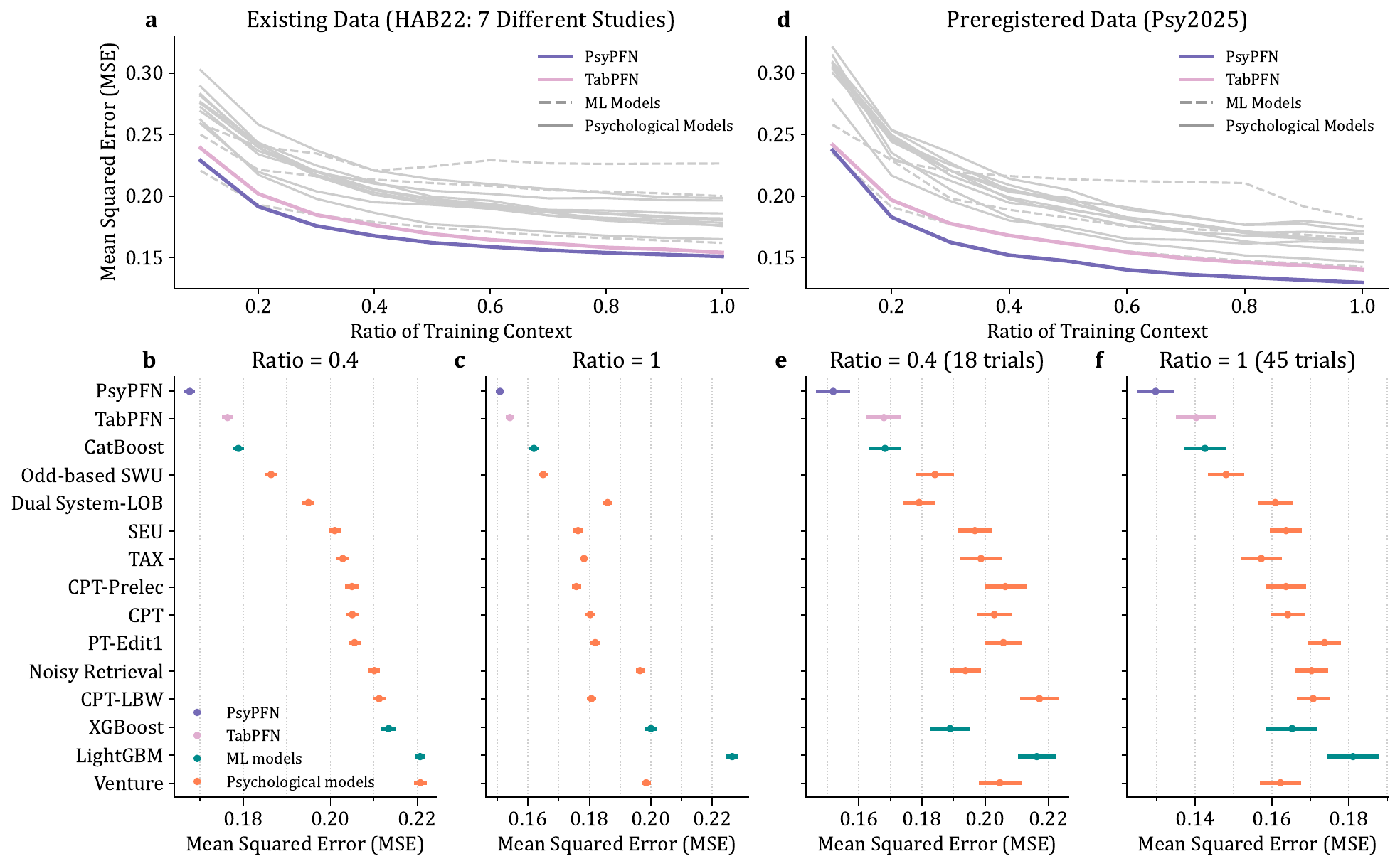}
\caption{\textbf{Predictive performance 
on HAB22 and Lu2025 datasets.} 
The evaluation compares PsyPFN against TabPFN (a generic tabular Transformer lacking psychological priors), aggregated ML models (e.g., XGBoost), and psychological models (e.g., CPT).
\textbf{a--c,} Evaluation on the HAB22 dataset, which contains 7 distinct studies \citep{plonsky2025predicting, he2022wisdom}. 
\textbf{a,} MSE learning curves as a function of the training context ratio (0.1 to 1.0). Among the tested psychological and machine learning models, PsyPFN has the best predictive performance.
\textbf{b,c,} Detailed model comparisons at a sparse context ratio of 0.4 and the full context ratio of 1.0, respectively. 
\textbf{d--f,} Evaluation on the preregistered Psy2025 dataset ($N_{\mathrm{subject}}=200$). As predicted, PsyPFN reaches best performance.
\textbf{d,} MSE learning curves across ratios. 
\textbf{e,f,} Model comparisons at a ratio of 0.4 (corresponding to 18 trials) and a ratio of 1.0 (45 trials). 
Error bars denote standard error. Lower MSE indicates better predictive accuracy.}
\label{fig:performance_main}
\end{figure}

We evaluate PsyPFN's ability to predict individual risk preferences across three datasets: the HAB22 benchmark \citep{plonsky2025predicting, he2022wisdom}, our preregistered Psy2025 dataset, and the high-resolution Lu2025 dataset \citep{lu2025exploring}. Our primary focus is the \emph{few-shot regime}—situations with limited subject-specific data (e.g., fewer than 50 trials)—which is common in many laboratory paradigms, field studies, and some clinical assessments.


PsyPFN is first evaluated on the HAB22 dataset, a large-scale compilation of classic decision-making experiments. To simulate varying amounts of subject-specific data, we systematically change the size of the context set provided to the model. Specifically, for each subject, a subset of the training data is sampled according to a training (context) ratio ranging from 0.1 to 1.0 in steps of 0.1, while keeping the test (query) set fixed. At the maximum ratio of 1.0, individual context sets contain 41 to 135 trials, depending on the subject and the corresponding experiment. Accordingly, context sizes at lower ratios correspond to proportionally fewer trials.

Fig.~\hyperref[fig:performance_main]{\ref{fig:performance_main}a} shows the Mean Squared Error (MSE) trends as a function of the context ratio. 
PsyPFN achieves the best performance among all models, followed by TabPFN \cite{hollmann2025accurate} (a state-of-the-art tabular prediction model without psychological priors). Notably, even with minimal data, PsyPFN maintains low error rates, exhibiting superior data efficiency. 

Fig.~\hyperref[fig:performance_main]{\ref*{fig:performance_main}b,c} provides a detailed comparison of MSE across models at context ratios of 0.4 and 1.0. PsyPFN consistently outperforms both machine-learning baselines (e.g., XGBoost, CatBoost) and traditional psychological models (e.g., CPT). The performance gap becomes much wider in the sparse condition (ratio = 0.4), where PsyPFN maintains substantially lower error.
Among the ML baselines, CatBoost \citep{prokhorenkova2018catboost} performs the best, whereas XGBoost \citep{chen2016xgboost} and LightGBM \citep{ke2017lightgbm} show the weakest performance. The psychological models display broadly similar performance levels. Overall, PsyPFN achieves the most reliable predictions across both sparse and full-data settings.

For generalization evaluation, PsyPFN is further tested on Psy2025, a pre-registered dataset collected from 200 participants, each completing 50 binary gamble trials sampled from either a random risky-risky gamble pool or a risky-safe pool of gambles (Fig.~\hyperref[fig:performance_main]{\ref*{fig:performance_main}d-f}). This hybrid design differs substantially from the historical distributions in HAB22. Across all context ratios, PsyPFN maintains a clear performance advantage. The gap is especially pronounced in the sparse regime (ratio = 0.4), where only a small subset ($N_{trial}=18$) of each participant’s trials is provided as context. 
Despite the shift in both payoff distributions and structural regularities, PsyPFN remains the most accurate predictor on Psy2025. These findings indicate that pre-training, coupled with in-context learning, can achieve high predictive accuracy while bypassing the complex fitting procedures required by traditional models.


\begin{figure}[!t]
\centering
\includegraphics[width=1.0\textwidth]{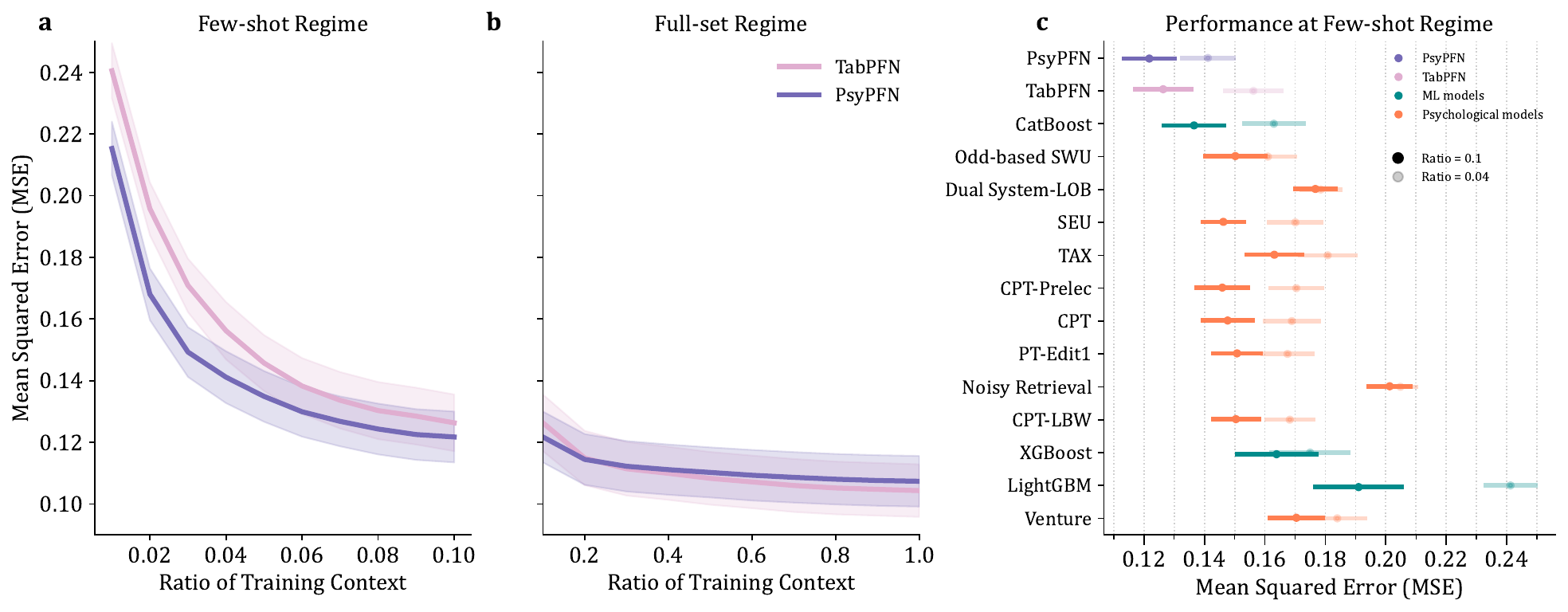}
\caption{\textbf{Probing PsyPFN's scalability and boundary conditions on Lu2025.} 
The dataset comprises 21 subjects with 835--1025 trials each \citep{lu2025exploring}. The length of each individual training set at the ratio of 1.0 ranges from 751 to 922.
\textbf{a,} {Few-shot regime.} Evaluation on a subsampled dataset (10\% of total trials) simulates standard experimental conditions. PsyPFN (purple) consistently outperforms TabPFN (pink) across context sizes, replicating the advantage observed in HAB22.
\textbf{b,} {Full-set regime.} Evaluation using the complete trial history (up to $\approx$900 context trials). A performance crossover occurs at $\approx$300 trials (ratio = 0.3), where the pure statistical learning of TabPFN begins to outperform the prior-guided inference of PsyPFN. 
\textbf{c,} {Model performances in the few-shot regime.} 
All benchmark models evaluated at two context sizes (opaque: ratio = 0.1; transparent: ratio = 0.04).
Error bars denote standard error across subjects. Lower MSE indicates better predictive accuracy.
}
\label{performance_lu2025}
\end{figure}

The Lu2025 dataset \citep{lu2025exploring}, distinguished by its high resolution ($N_{\mathrm{trial}} > 800$) and fixed risky-safe structure, can be used to probe the scalability and boundary conditions of our approach across vastly different data regimes. First, a typical data-constrained experimental setting is simulated by restricting the model's access to a small fraction of the data. Specifically, a few-shot subset (10\% of the full context data) is sampled and evaluated across varying context ratios. As illustrated in Fig.~\hyperref[performance_lu2025]{\ref*{performance_lu2025}a,c}, PsyPFN retains its predictive advantage in this regime. Consistent with our findings on HAB22 and Psy2025, the model effectively extracts subject-specific risk preferences from limited observations.

However, extending the analysis to the full context set reveals an important boundary condition (Fig.~\hyperref[performance_lu2025]{\ref*{performance_lu2025}b}). 
Once the context surpasses roughly 300 trials, TabPFN's performance steadily improves with increasing context length and eventually slightly exceeds PsyPFN. 
This crossover indicates a performance trade-off: PsyPFN’s synthetic priors provide a substantial advantage in data-scarce regimes, whereas in data-rich regimes, the fully data-driven baseline (TabPFN) can eventually exploit behavioral nuances that may lie outside the generative scope of our synthetic training data.


\subsection{Synthetic priors offer superior inductive biases compared to human data or explicit theories}
\begin{figure}[t!]
\centering
\includegraphics[width=1\textwidth]{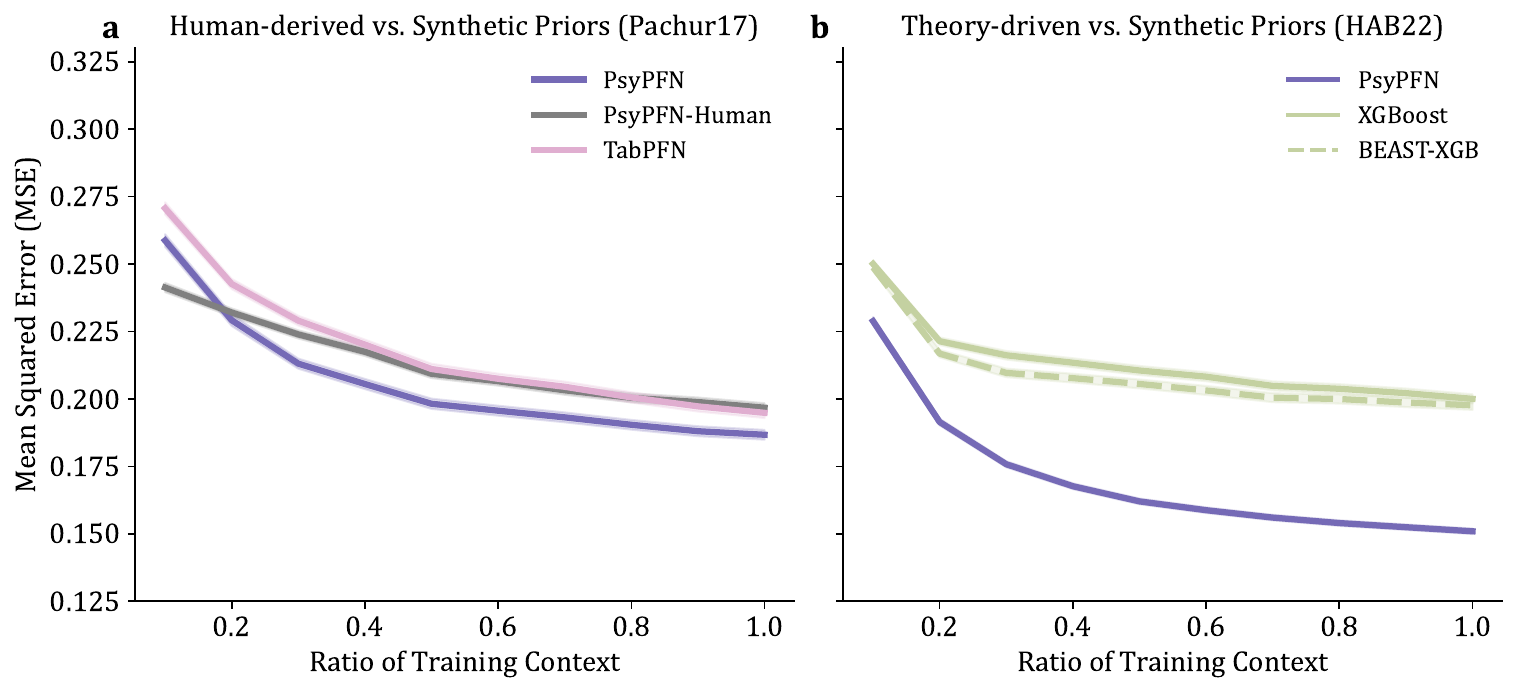}
\caption{\textbf{Synthetic priors offer superior inductive biases compared to human data or explicit theories.} 
\textbf{a,} Human-derived vs. synthetic priors on the Pachur17 subset.
PsyPFN-Human (gray), trained on real human data (HAB22 excluding Pachur17), shows reasonable initial performance but fails to improve with increased context, eventually converging to performance levels comparable to the standard TabPFN (pink). In contrast, PsyPFN (purple), relying on synthetic priors, achieves the lowest prediction error.
\textbf{b,} Theory-driven vs. synthetic priors on the HAB22 benchmark. 
Augmenting XGBoost with BEAST theoretical predictions (BEAST-XGB) improves performance, confirming that theory-driven inductive biases are valuable. However, PsyPFN still outperforms this theory-augmented baseline across all context ratios. This demonstrates that, with learned synthetic priors, this kind of in-context inference captures individual heterogeneity better than static theoretical features.}
\label{fig:priors_comparison}
\end{figure}


To evaluate the inductive biases stemming from synthetic data, human data, and generic data, we compare PsyPFN (synthetic priors) against two baselines: \textit{PsyPFN-Human}, a variant fine-tuned on real human data to capture domain-specific priors; and TabPFN, representing a general-purpose, domain-agnostic prior. During the experiments, 
the Pachur17 subset~\citep{pachur2017dares} is utilized as testing data, while the remaining HAB22 datasets except Pachur17 are used as training data for learning PsyPFN-Human.
As shown in Fig.~\hyperref[fig:priors_comparison]{\ref*{fig:priors_comparison}a}, PsyPFN-Human outperforms the standard TabPFN in the extreme few-shot regime (context ratio = 0.1), indicating that aggregated human data provides useful information for cold-start prediction. However, this advantage diminishes as more context becomes available. Once the context ratio exceeds 0.4, the performance of PsyPFN-Human converges to that of the standard TabPFN. This convergence suggests that the priors derived from the training subjects fail to provide sustained generalization benefits for new individuals as sample sizes increase. 

In contrast, PsyPFN, trained on diverse synthetic priors, consistently achieves the lowest error across all context lengths. This suggests that our synthetic approach effectively mitigates the data scarcity constraints associated with empirical datasets, yielding priors that support robust few-shot generalization.

To evaluate the efficacy of theory-driven inductive biases, we compare PsyPFN with \emph{BEAST-XGB}, an adapted version of the state-of-the-art BEAST-GB model~\citep{plonsky2025predicting}, which augments standard XGBoost with simulation-based predictions from the BEAST theory \citep{erev2017anomalies}. Fig.~\hyperref[fig:priors_comparison]{\ref*{fig:priors_comparison}b} illustrates the performance on the HAB22 benchmark. Incorporating BEAST features improves the performance of standard XGBoost, confirming that behavioral theories provide valuable predictive signals. However, PsyPFN still maintains a clear performance advantage over the theory-augmented baseline. This superiority is consistent across other datasets, including our preregistered Psy2025 and Lu2025 (see Supplementary Fig.~\ref{11_beastgb_lu2025}). Notably, PsyPFN achieves this accuracy while being faster, bypassing the computationally expensive simulations required by BEAST.

\subsection{Recovering psychophysical laws and latent decision strategies}

\begin{figure}[!t]
\centering
\includegraphics[width=1.0\textwidth]{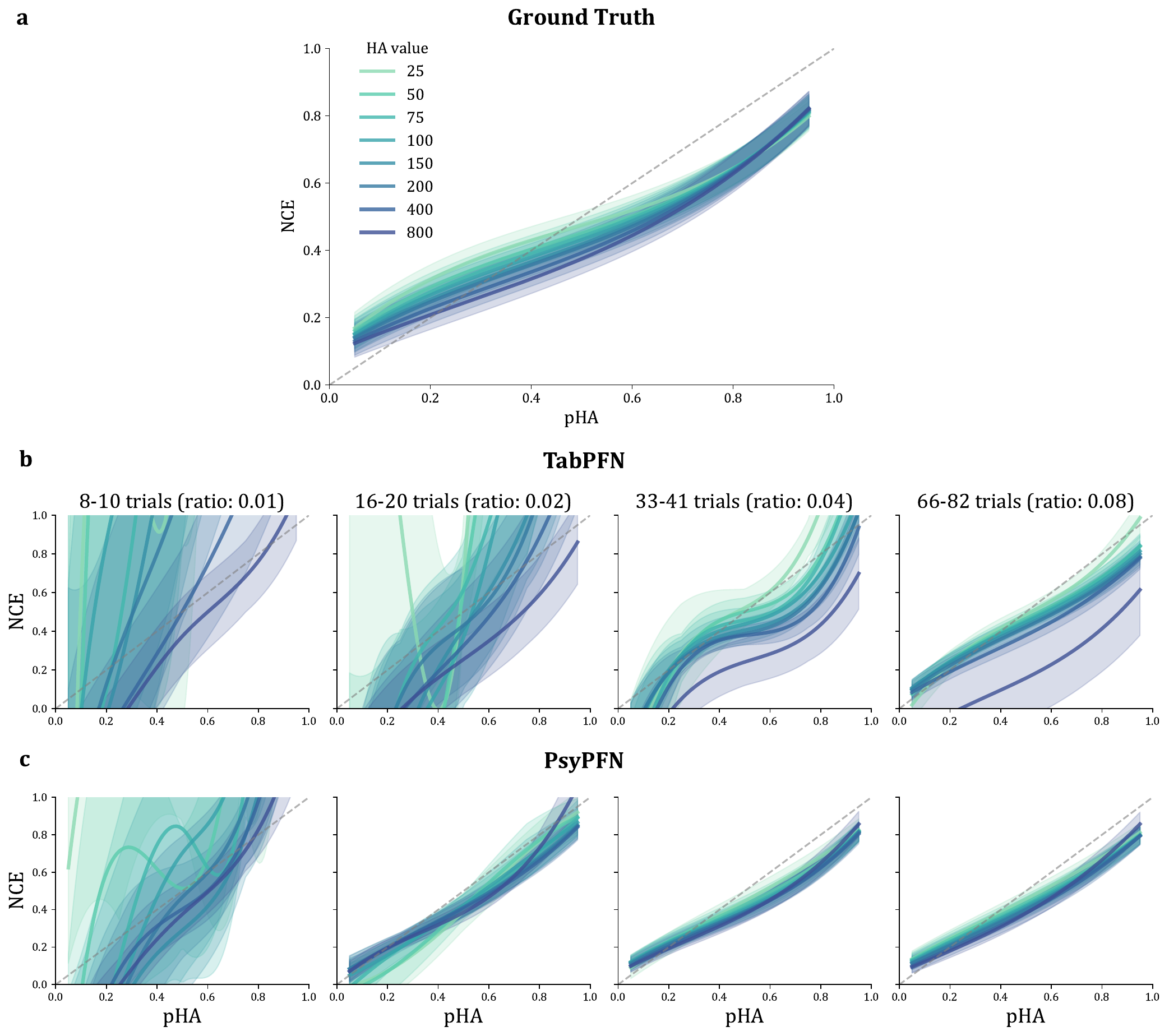}
\caption{\textbf{Recovering subjective risk perceptions (NCE curves) from sparse data.}
The Normalized Certainty Equivalent (NCE) quantifies how individuals subjectively value a gamble relative to its value range; NCE along the diagonal line indicates that the subjective value of the gamble is equal to its expected value.
\textbf{a,} Ground truth. Population-level NCE curves are estimated from the full Lu2025 dataset. Beyond the classic inverse-S pattern, the curves capture richer probability–magnitude interactions, providing a detailed structural benchmark.
\textbf{b, }NCE curves inferred by TabPFN using different context ratio. The recovered functions show substantial noise and inconsistent patterns across payoff magnitudes (HA), indicating limited grasp of the underlying structure.
\textbf{c, }Under the same conditions, PsyPFN produces smooth, coherent NCE curves that retain both the inverse-S shape and the ordinal relationships among payoff magnitudes. The model also recovers the probability–magnitude interactions visible in the ground truth, aligning closely with established empirical regularities.}
\label{fig:nce_curves}
\end{figure}

While individual choice prediction accuracy (MSE) provides a quantitative benchmark, it does not guarantee that a model captures the underlying cognitive processes driving choices. A scientifically valid model should not only predict \emph{what} an individual chooses but also accurately represent \emph{how} they perceive value and risk, and distinguish \emph{which} strategies they employ.

\subsubsection{Recovering individual subjective risk perceptions}
Specifically, a robust model should recover the characteristic distortions in probability weighting (e.g., overweighting small probabilities) and subjective utility described by prospect theory \citep{kai1979prospect}.
To assess this cognitive fidelity, we utilize the Lu2025 dataset \citep{lu2025exploring} to reconstruct the \emph{Normalized Certainty Equivalent} (NCE) curves for each participant. 
The NCE metric measures the specific outcome value at which a participant is indifferent between accepting a risky gamble and its certain alternative, normalized by the outcome magnitude scale.
The resulting NCE curves capture how objective probabilities and outcomes are subjectively transformed in decision-making. 
We treat the NCE curves derived from the full, high-resolution dataset as the ground truth (Fig.~\hyperref[fig:nce_curves]{\ref*{fig:nce_curves}a}). The detailed procedure for fitting NCE curves is described in Appendix.\ref{sec::fitting_method}.

The NCE curves inferred from TabPFN and PsyPFN are illustrated in Fig.~\hyperref[fig:nce_curves]{\ref*{fig:nce_curves}b} and Fig.~\hyperref[fig:nce_curves]{\ref*{fig:nce_curves}c}, respectively, both of which are using only a small fraction of the data (few-shot context). 
It can be seen that, PsyPFN demonstrates a remarkable ability to recover population-level psychophysics. Even with a sparse context (16-20 trials, context ratio = 0.02), PsyPFN reconstructs smooth, inverse-S-shaped NCE curves that closely align with the ground truth. This indicates that the model has internalized a strong prior for the non-linear transformation of probabilities characteristic of human cognition.
In contrast, TabPFN struggles to produce coherent psychophysical functions, exhibiting high variance and inconsistent shapes (Fig.~\hyperref[fig:nce_curves]{\ref*{fig:nce_curves}b}). 
Additional analyses in Appendix~\ref{NCE_appendix} further confirm that PsyPFN retains stable interpretability across varying probabilities and outcome magnitudes, whereas TabPFN deviates from normative psychophysical patterns.

\subsubsection{Distinguishing decision strategies in the embedding space}
\begin{figure}[!t]
\centering
\includegraphics[width=0.9\textwidth]{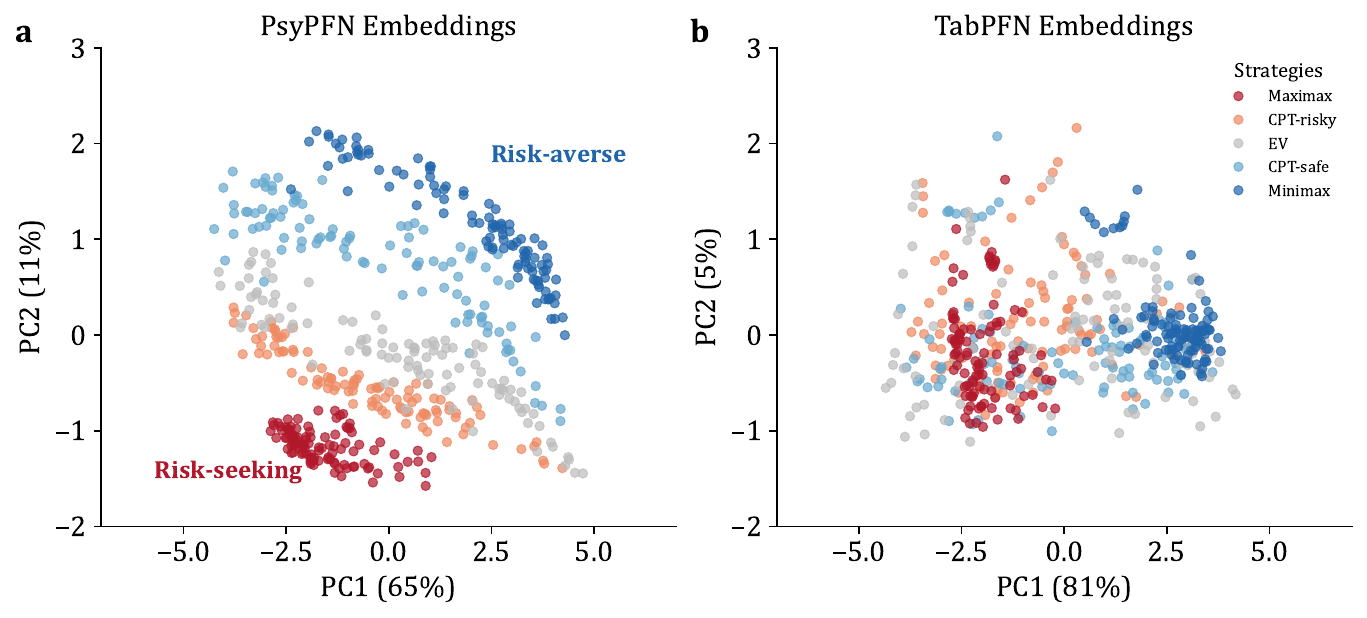} 
\caption{\textbf{Visualization of the embedding structures of five decision strategies using PCA.} 
The embeddings of synthetic subjects following five decision strategies (Maximax, CPT-risky, EV, CPT-safe, and Minimax) are projected onto the first two principal components.
\textbf{a,} In PsyPFN embedding space, the five strategies form well-separated clusters arranged along a continuous trajectory. This trajectory aligns with a gradient of risk preference, from risk-seeking strategies (Maximax; CPT-risky) through the risk-neutral EV to risk-averse strategies (CPT-safe and Minimax). PC1 and PC2 explain 65\% and 11\% of the variance, respectively.
\textbf{b,} The TabPFN embeddings show substantial overlap across strategies, with no clear ordering in the PC1--PC2 space, despite PC1 explaining a larger proportion of variance (81\%).}
\label{fig:pca_embedding}
\end{figure}

Beyond fitting psychophysical curves, we further investigate whether PsyPFN constructs a meaningful internal representation of high-level decision strategies. We generate a synthetic probe dataset with five strategy profiles, from extreme risk-seeking to extreme risk-aversion, and extract their high-dimensional embeddings. These strategies are: Maximax (chooses the highest possible payoff), CPT-risky (risk-seeking CPT), Expected Value (EV, risk-neutral), CPT-safe (risk-averse CPT), and Minimax (minimizes worst-case loss).
For comparison, the same procedure is applied to the original TabPFN, which extracts embeddings under identical conditions. Principal Component Analysis (PCA) is used to analyze the structure of  the embedding space, by projecting the embeddings onto the first two principal components (PC1 and PC2).

As shown in Fig.~\hyperref[fig:pca_embedding]{\ref*{fig:pca_embedding}a}, PsyPFN effectively distinguishes these heterogeneous strategies into well-separated clusters within the linear subspace defined by the first two components (Explained Variance: PC1 65\%, PC2 11\%). 
Most importantly, the embedding space exhibits a semantic topology: strategies are ordered along a clear trajectory corresponding to risk appetite—from Maximax (risk-seeking) through Expected Utility (neutral) to Minimax (risk-averse).

In contrast, the corresponding PCA projections of TabPFN embeddings (Fig.~\hyperref[fig:pca_embedding]{\ref*{fig:pca_embedding}b}) show substantial overlap across strategies, with no clear ordering along PC1 or PC2. Although PC1 explains a larger proportion of variance (81\%), this component does not align with strategy identity or risk preference, suggesting that high-level decision strategies are not organized along dominant axes in TabPFN’s embedding space.

To quantitatively validate this visual separation, a linear probing analysis (Logistic Regression, 5-fold CV) is performed on the two-dimensional PCA projections of the embeddings.
PsyPFN achieves a high classification accuracy of 88.95\% using only the first two principal components, whereas TabPFN achieves only 47.43\%.
Although both models encode sufficient information for classification in their full high-dimensional spaces (accuracy $>99\%$ for both in 32 dimensions), the contrast in the low-dimensional subspace reveals a critical structural difference: PsyPFN encodes decision strategies as the \emph{dominant} sources of variation (captured by PC1 and PC2), whereas TabPFN buries these patterns in the lower-variance components. Furthermore, an architectural probe using Mixture-of-Experts confirms that the model spontaneously allocates different computational modules to distinctly structured gambles (see Appendix \ref{MoE_analysis}).
This implies that PsyPFN does not merely memorize mapping rules but learns a compact, interpretable manifold of human decision-making behaviors.




%% file: discussion_new.tex
\section{Discussion}
In this work, we introduce PsyPFN, a probabilistic framework that models individual risk prediction as an in-context learning task. Through training on a large-scale synthetic corpus generated from psychological theories, PsyPFN learns a meta-level decision-making model that supports rapid adaptation to new individuals. Across multiple datasets, it consistently outperforms both psychological models and general-purpose machine learning methods, particularly in the data-scarce regimes that characterize the majority of behavioral research and clinical assessments.

A central finding of this work is that synthetic priors provide a highly effective inductive bias, serving as a robust alternative to priors derived directly from empirical data. Although real behavioral data are, in principle, the most ecologically valid source of prior knowledge, our results reveal that the limited resolution and coverage of currently available datasets impose substantial constraints on model generalization. When a model is trained exclusively on such datasets, it tends to overfit dataset-specific statistical regularities, such as characteristic levels of risk aversion or particular gamble formats. As shown in Fig.~\ref{fig:priors_comparison}, priors derived from human data often become rigid, making it difficult for the model to adapt when a new individual deviates from the average behavioral patterns observed during training. 
In contrast, the synthetic data pipeline enables the construction of a substantially broader hypothesis space. Through simulating a wide range of theoretical agents—including expected utility maximizers, CPT variants, and multiple heuristic strategies—the model is exposed to diverse behavioral patterns that extend well beyond what any single empirical dataset can capture. This diversity encourages PsyPFN to acquire a flexible meta-learning capability that infers the decision rule most compatible with the available context, rather than relying on a single prototype of human behavior.

In parallel with the diversity of the synthetic training data, the design of an appropriate evaluation benchmark presents a nontrivial challenge. Existing datasets, including HAB22 and Lu2025, repeatedly rely on predefined gamble sets, leading to highly similar distributions across subjects. This limited variability constrains their ability to meaningfully evaluate models that aim to generalize beyond fixed experimental regimes.
To address this limitation, Psy2025 is introduced in this work, which substantially increases behavioral diversity by randomly sampling gambles from large pools for each participant, while maintaining relatively short individual sequences. This design more closely reflects real-world decision-making, where individuals encounter sparsely observed choice environments. As a result, Psy2025 provides a more demanding and representative benchmark for assessing few-shot generalization. PsyPFN’s strong performance on Psy2025 highlights its robustness in practical settings characterized by limited and diverse behavioral data.

In addition to its performance advantages, an important emergent property of PsyPFN is its ability to recover interpretable psychophysical functions without explicit supervision. As shown in the NCE analysis (Fig.~\ref{fig:nce_curves}), PsyPFN spontaneously reconstructs the classic inverse-S probability weighting function and diminishing sensitivity in outcome valuation predicted by Prospect Theory \citep{kai1979prospect}. It also reproduces more fine-grained patterns observed in behavioral data, such as the \textit{peanuts effect} \citep{lu2025exploring, weber2005playing}, where small-stakes gambles are treated disproportionately differently from large-stakes ones. 
Moreover, analysis of the model embedding space reveals that decision strategies with distinct risk profiles are arranged along coherent, low-dimensional axes corresponding to risk sensitivity. This suggests that PsyPFN encodes valuation principles as dominant sources of variation within a structured representation space. In contrast, TabPFN, as a general tabular prediction model, fails to recover coherent and theoretically interpretable psychophysical curves and does not exhibit structured representations in the embedding space, even though its predictive performance can be competitive in certain regimes. In conclusion, PsyPFN serves not only as a predictive model but also as a potential tool for digital phenotyping, capable of inferring individual-level psychometric signatures from short behavioral sequences.

Although PsyPFN represents a step toward more general-purpose models for decision science, several limitations remain.
First, in data-rich regimes, the model is inherently constrained by the generative scope of its synthetic training data, which may not fully capture the subtle behavioral complexities observable in large collections of human decision sequences. Nevertheless, acquiring several hundred trials per participant is rarely feasible in typical laboratory, field and clinical settings.
Second, the model architecture is constrained by the Transformer’s context window, which limits its ability to exploit long behavioral histories. Future work could incorporate linear attention mechanisms \citep{katharopoulos2020transformers}, recurrent architectures such as RWKV \citep{peng2023rwkv} or Mamba \citep{gu2024mamba} to support longer-term accumulation of evidence.
Third, our present scope is limited to binary risky choices involving two-outcome gambles. This class of tasks is widely used and covers much of the core paradigm in behavioral economics and decision neuroscience. However, many real-world datasets include gambles with more than two possible outcomes, as well as alternative paradigms such as multi-alternative choice, ambiguity, and feedback-based learning (e.g., bandit tasks). Extending the synthetic data generator to span richer outcome structures and a broader ontology of decision tasks is therefore an important direction for expanding the generality of PsyPFN.
Finally, while PsyPFN shows robustness to distribution shifts (Psy2025), its generalization ultimately depends on the breadth of its synthetic training distribution. Future work could explore curriculum-learning strategies \citep{bengio2009curriculum} that gradually expand the complexity of synthetic subjects, enabling closer approximation of the diversity found in human cognition.

%% file: 6_conclusion.tex
\section{Conclusion}\label{sec13}
In this work, we present PsyPFN,  a framework that reframes individual risk prediction as an in-context learning task constrained by psychological inductive biases. By training on vast, theory-grounded synthetic dataset, our model bridges the gap between the interpretability of cognitive models and the predictive power of deep learning.
Methodologically, we demonstrate that synthesizing diverse behavioral phenotypes from established theories provides an effective surrogate for training robust models, thereby addressing the data-scarcity bottleneck inherent in behavioral research. 
Theoretically, our results suggest that aligning the model's inductive biases with theories of human cognition is a critical factor for achieving robust few-shot generalization.
Practically, PsyPFN provides a tool for digital phenotyping, enabling researchers to estimate individual psychometric traits from limited observations to support personalized interventions and policy design.


%% file: 7_methods.tex
\section{Methods}\label{sec11}

\subsection{Human datasets and experimental protocol}

\subsubsection{Task paradigm}

Our goal is to predict an individual's choices on unseen gambles given a small sample of their past decisions. We focus on the standard binary choice task, where a participant selects their preferred option from two gambles (each with one or two probabilistic payoffs). 

Specifically, within each trial, the two gambles are designated as option A and option B, which are mapped to labels 0 and 1 for prediction. The contextual information associated of the gamble pair, such as basic payoffs and probabilities, along with corresponding statistical and psychological features, can be formalized as an 18-dimensional vector. Conditioned on the learned priors of an individual’s decision-making patterns, the model predicts the preferred option, namely the choice label, based on this vector.

\subsubsection{Existing benchmarks}

\noindent\textbf{HAB22}
The HAB22 dataset \citep{he2022wisdom,plonsky2025predicting} comprises seven subsets drawn from previously published experiments:
Erev17App~\citep{erev2017anomalies},
Fiedler12~\citep{fiedler2012dynamics},
Pachur17~\citep{pachur2017dares},
Pachur18~\citep{pachur2018prospect},
Rieskamp~\citep{rieskamp2008probabilistic},
Stewart15~\citep{stewart2015origin}, and
Stewart16~\citep{stewart2016eye}.
Across these studies, the dataset includes 658 subjects and 1565 gambles. These gambles span both gain-only and mixed types, with gambles generated either randomly or using manually specified payoff structures depending on the original experiment. Each participant completed 46-150 gambles without receiving feedback.

\noindent\textbf{Lu2025}
The Lu2025 dataset~\citep{lu2025exploring} employs a binary choice paradigm in which participants choose between a two-outcome risky gamble and a sure reward. The risky gambles consist of 40 combinations of outcome magnitudes (25-800 CNY) and winning probabilities (0.05, 0.25, 0.5, 0.75, 0.95), with the alternative outcome fixed at 0. For each gamble, the sure reward is varied adaptively across repeated trials to estimate subjective indifference points. This design provides high-resolution assessments of risk preference by pairing each risky option with multiple, monotonically increasing sure rewards. The dataset comprises 21 participants, each completing approximately 835-1025 trials.

\subsubsection{Data collection of Psy2025}
\label{sec:Data collection}
We collect the Psy2025 dataset through the Prolific platform \citep{palan2018prolific}. A total of 200 valid participants are recruited, each completing 50 binary gamble trials. The gamble pools are generated following the procedure described in Sec.~\ref{sec:Gambles structures generation}: a random risky-risky pool of 5000 gambles and a risky-safe pool of 3574 gambles. 
For each participant, each trial is independently assigned to the risky-risky pool with a probability of 70\% and to the risky-safe pool with a probability of 30\%. Gambles are presented sequentially in the participant's browser, where each trial involves choosing between option A and option B. A schematic example of the task interface is shown in Supplementary Fig.~\ref{10_human_study_page}. The study was approved by the Institutional Review Boards of the School of Psychological and Cognitive Sciences at Peking University. Participants were paid approximately £7.30 per hour for participation. 

To ensure data quality, two attention-check trials are inserted at the beginning and end of the sequence. In each trial, one option clearly dominates the other (e.g., Option A: 0/-50 with 10\% chance, vs. Option B: 75/30 with 50\% chance).
Participants who fail either trigger are excluded. Our human study experiment is pre-registered on the AsPredicted platform \citep{p2021pre}. Further details are available at \href{https://aspredicted.org/nrj5-b6qm.pdf}{https://aspredicted.org/nrj5-b6qm.pdf}.

Each participant's decisions are compiled together with their individualized gamble set to form the Psy2025 dataset. The final dataset comprises 200 subjects, each contributing 50 trials, with an overall ratio of 58\% risky-risky to 42\% risky-safe gambles across all trials.



\subsection{Synthetic decision-making dataset generation}

PsyPFN is trained on a large-scale synthetic dataset, and the empirical datasets (e.g., HAB22, Lu2025) are strictly reserved for evaluation. The synthetic dataset is generated with the aim of covering the broad space of decision environments and psychological mechanisms observed in real-world studies. The generation process consists of three phases: (1) generating a comprehensive pool of gamble structures, (2) simulating diverse synthetic subjects to generate choices, and (3) extracting features and filtering data.

\subsubsection{Gamble structure generation}
\label{sec:gamble_gen}
\label{sec:Gambles structures generation}
Each gamble consists of two options, A and B. Option $X \in \{A, B\}$ offers a high payoff $H_X$ with a probability $p_X$ and a low payoff $L_X$ otherwise. Two distinct types of gamble pools are constructed to emulate the structural variability seen in empirical tasks (e.g., HAB22):

\begin{itemize}
    \item \textbf{Risky-Risky Gambles:} Generated with minimal constraints to maximize coverage of the parameter space. Payoffs and probabilities are sampled randomly, allowing for diverse risk-reward trade-offs (see Supplementary Alg.~\ref{algo_random_gamble_app}).
    \item \textbf{Risky-Safe Gambles:} Explicitly designed to mimic classic experimental tasks where a ``Risky'' option (A, with a potential zero outcome) is paired with a ``Safe'' option (B, a sure payoff). This structure facilitates the learning of risk preferences (see Supplementary Alg.~\ref{algo_risky_gamble_app}).
\end{itemize}

We pre-generate a large pool of gambles (approx. 20000 risky-risky and 8500 risky-safe gambles). For each synthetic subject, a subset of 300-1700 gambles is randomly sampled from this pool. As shown in Supplementary Fig.~\ref{3_gamble_dist}, this dual-pool strategy effectively covers the manifolds of empirical datasets like Lu2025.


\subsubsection{Subject simulation and choice generation}
To simulate realistic choice variability, we compile a set of psychological models, consisting of 7 non-heuristic models (e.g., CPT) and 7 heuristic models (e.g., Minimax, Priority Heuristic). Detailed formulations and parameter priors are provided in Supplementary Tab.~\ref{Tab2} and Section~\ref{app:psych_models}.
We simulate 6000 synthetic subjects (4000 for the risky-risky datasets and 2000 for the  risky-safe ones). For each subject, a model is randomly selected, and its parameters are sampled from literature-based priors (e.g., CPT exponent $\alpha \sim \mathcal{N}(0.9, 0.4)$), ensuring a diverse range of risk preferences.

The decision mechanism depends on the model type:
\begin{itemize}
    \item \textbf{Non-heuristic Models:} We calculate the subjective utility $U(X)$ for each option. For instance, under CPT, utilities are derived using the value function: $u(x) = \mathrm{sign}(x) \cdot \lambda^{\mathbb{I}(x<0)}|x|^\alpha$ (controlling loss aversion $\lambda$ and outcome sensitivity $\alpha$), and a two-parameter probability weighting function \citep{gonzalez1999shape, zhang2012ubiquitous}: $w(p) = (1 + \exp(-\gamma \cdot \ln \frac{p}{1-p}-\delta_0))^{-1}$. The probability of choosing option B is determined via a softmax function:
    \begin{equation}
        P(\text{Choice}=\text{B}) = \frac{1}{1 + \exp(-T \cdot (U(B) - U(A)))}
    \end{equation}
     where $T$ governs the determinism of the choice (inverse temperature).
    
    \item \textbf{Heuristic Models:} These models compare options based on lexicographic rules or algebraic heuristics to produce a deterministic preference. To simulate noise, we apply an $\epsilon$-greedy error mechanism: the preferred option is flipped with a sampled error probability $\mu \sim 0.2 \cdot \mathrm{Beta}(0.5, 5)$. 
\end{itemize}

\subsubsection{Feature extraction and preprocessing}
The final input to PsyPFN is an 18-dimensional vector per trial, containing the raw gamble parameters and the extracted features. Following previous work \citep{plonsky2025predicting}, we employ two categories of simple features (See Supplementary Tab.\ref{Tab:ap_features} for details):
\begin{enumerate}
    \item \textbf{Naive Features:} Analytical properties such as Expected Value (EV), standard deviation, and probability differences.
    \item \textbf{Simulation-based Features:} Estimated win rates and relative comparisons (e.g., $P(A > B)$) derived from 10000 Monte Carlo simulation rounds assuming correlated sampling. 
\end{enumerate}
Note that unlike \citep{plonsky2025predicting}, computationally expensive features, such as those derived from the BEAST model \citep{erev2017anomalies}, are excluded to maintain efficiency, retaining only features capable of rapid computation through analytical derivation or simple sampling.

Finally, to prevent the model from learning trivial rules, we filter out trials with strict dominance relationships (where one option is superior in all attributes). The resulting choice distributions (Supplementary Fig.~\ref{3_syn_choice_dist}) confirm that our simulation pipeline successfully captures the decision patterns observed across the various experiments of HAB22.

\subsection{Model architecture and training} 
\subsubsection{Model architecture}
PsyPFN is constructed as a meta-learned model for binary risky decision-making, leveraging the architecture of TabPFN \citep{hollmann2025accurate} to perform efficient in-context learning. Unlike traditional methods that require iterative parameter optimization for each new subject, PsyPFN approximates Bayesian inference directly. It takes a context dataset of historical decisions $\mathcal{D}_{\text{ctx}} = \{(x_i, y_i)\}_{i=1}^n$ and a query gamble $x_{\text{test}}$ as input, and outputs the posterior predictive distribution $p(y_{\text{test}} | x_{\text{test}}, \mathcal{D}_{\text{ctx}})$. This allows the model to implicitly infer a subject's latent decision patterns (e.g., risk aversion, probability weighting) from the context and generalize to unseen gambles in a single forward pass.

The core of PsyPFN is a Transformer-based architecture that handles decision data as a sequence. 
Let $x_i$ denote the feature vector of a gamble (6-dimensional gamble structure and 12-dimensional extracted features) and $y_i$ denote the binary choice. 
The model employs a feature encoder $\phi_g$ and a choice encoder $\phi_c$ to map raw inputs into a high-dimensional latent space:
\begin{equation}
    E_i^{\text{gamble}} = \phi_g(x_i) \in \mathbb{R}^{L \times d}, \quad E_i^{\text{choice}} = \phi_c(y_i) \in \mathbb{R}^{d},
\end{equation}
where $L$ is the dimension of original feature vector $x_i$, and $d$ is the embedding dimension. The context and query are then flattened into a sequential input representation:
\begin{equation}
    S = [E_1^{\text{gamble}}, E_1^{\text{choice}}, \dots, E_n^{\text{gamble}}, E_n^{\text{choice}}, E_{\text{test}}^{\text{gamble}}, \texttt{[MASK]}].
\end{equation}
This sequence is fed into a stack of Transformer encoder layers. Through the self-attention mechanism, PsyPFN effectively performs two levels of integration:
\begin{itemize}
    \item \textbf{Intra-decision modeling:} By attending to features within the same decision instance, the model captures the interaction between gamble attributes (e.g., payoff vs. probability).
    \item \textbf{Inter-decision modeling:} By attending across different instances in the sequence, the model retrieves relevant historical precedents to calibrate its prediction for the current query, effectively ``learning'' the subject's specific psychological profile.
\end{itemize}
Finally, the representation corresponding to the query position is passed through a decoder to output the probability of choosing the risky or safe option.

\subsubsection{Model training}
Building on a pretrained TabPFN model, a general-purpose framework for tabular prediction, PsyPFN is fine-tuned using the synthetic datasets described above.
The training objective is to maximize the likelihood of the true choice given the context, effectively teaching the model to simulate the decision processes of diverse synthetic agents.



\noindent\textbf{Data Sampling and Augmentation.}
To promote robustness and avoid overfitting to fixed input patterns, we construct a mixed training pool and apply multiple  feature augmentation strategies. Concretely, we first sample 1000 individual datasets from the risky-risky synthetic set and 1000 from the risky-safe set, then mix and shuffle them. At each training iteration, a single subject dataset is drawn from this pool and further partitioned into a context set and a query set to simulate the posterior prediction task \(p(y_{\text{test}}\mid X_{\text{test}}, X, y)\).

During feature augmentation, all core gamble attributes (payoffs and their probabilities) are preserved, while only auxiliary features and their ordering are modified. The detailed augmentation strategies are as follows:
\begin{itemize}
  \item \textbf{Feature removal.} Each feature vector contains 12 auxiliary features that can be removed to mimic missing or low-quality data. The number of removed features \(N\) is sampled from a truncated geometric-like distribution on \(\{0,\dots,12\}\); in other words, larger values of \(N\) are exponentially less likely.
  \item \textbf{Noise addition.} The auxiliary features are added random noise which is sampling from i.i.d.\ Gaussian noise \(\mathcal{N}(0,1)\). 
  The number of features needed to add noise is drawn uniformly from \(\{0,1,2,3\}\).
  \item \textbf{Feature shuffling.} The feature order is randomly permuted to enforce permutation invariance, preventing the model from exploiting positional cues.
\end{itemize}

\noindent\textbf{Context-Query Splitting.}
To allow the model to condition on histories of varying lengths, each sampled dataset is randomly partitioned into a context set $\mathcal{D}_{\text{ctx}}$ and a query set $\mathcal{D}_{\text{query}}$. The split ratio $R$ is drawn uniformly from ${0.1, 0.2, \ldots, 0.9}$ for each iteration.

\noindent\textbf{Optimization.}
The model parameters $\theta$ are optimized by minimizing the aggregate Cross-Entropy Loss over the query set:
\begin{equation}
    \mathcal{L}(\theta) = -\mathbb{E}_{\mathcal{D}} \left[ \frac{1}{|\mathcal{D}_{\text{query}}|} \sum_{(x_j, y_j) \in \mathcal{D}_{\text{query}}} \log p_\theta(y_j | x_j, \mathcal{D}_{\text{ctx}}) \right].
\end{equation}

The model is trained for 20 epochs using the Adam optimizer with a learning rate of 
$1\times 10^{-5}$ on an Ubuntu 22.04 server equipped with an NVIDIA GeForce RTX 4090, requiring approximately 10 hours to complete.

\subsection{Model evaluation and analysis}

\subsubsection{Baselines}

\noindent \textbf{Psychological models. } 
Several state-of-the-art psychological models are selected as baselines for comparison. Their abbreviations and full names are listed in Supplementary Table~\ref{Tab3}. All models are implemented strictly according to their original formulations and fitted using the L-BFGS-B algorithm with 10 independent optimization runs. The final parameter set is chosen from the best-performing run.

\noindent \textbf{Machine learning models.} Recently, machine learning models have demonstrated remarkable performance in small-sample classification tasks. In the experiments, three gradient boosting decision tree (GBDT)-based methods are chosen as baselines: XGBoost \citep{chen2016xgboost}, LightGBM \citep{ke2017lightgbm}, and CatBoost \citep{prokhorenkova2018catboost}. 
For all gradient boosting baselines, the number of boosting iterations is fixed at 1,000. The maximum tree depth is set to 6 for XGBoost and CatBoost, while the number of leaves is set to 31 for LightGBM.


\noindent \textbf{BEAST-GB.}
To facilitate comparison with theory-driven features, we implement BEAST-XGB, which augments the input of a standard XGBoost model with simulation-based features generated by the BEAST \citep{erev2017anomalies}. Prior state-of-the-art approaches, such as BEAST-GB \citep{plonsky2025predicting}, primarily focus on predicting population-level choice rates and have rarely been applied to individual-level choice prediction.

\noindent \textbf{TabPFN variants.} 
To assess the effectiveness of synthetic priors and explore the model properties, two variants of TabPFN are compared in the experiments:
\begin{itemize}
    \item \textbf{TabPFN}: the original general tabular prediction model serving as a domain-agnostic baseline without psychological priors.
    \item \textbf{PsyPFN-Human}: a variant of TabPFN finetuned on the HAB22 dataset (excluding the Pachur17 dataset) using the same settings as PsyPFN. The held-out Pachur17 dataset is used as the testing set.
\end{itemize}

\subsubsection{Evaluation settings}
We evaluate all models on three benchmark datasets---HAB22 \citep{he2022wisdom, plonsky2025predicting}, Lu2025 \citep{lu2025exploring}, and our preregistered Psy2025 dataset. 

HAB22 serves as the primary evaluation dataset, as its diverse data distribution enables assessment of a model's general decision-making capacity. Following its predefined 10-fold cross-validation scheme (9:1 train-test split), we iterate over all folds, treating each as the test set in turn. For every fold, we systematically vary the context length to simulate different levels of subject-specific history available at prediction time. Final results reflect the average performance across all folds.
To further assess whether synthetic data enhance model generalization, we conduct an additional evaluation on the \textit{Pachur17}  subset \citep{pachur2017dares}. Pachur17 provides stable behavioral estimates (122 participants, each completing 105 risky-choice problems) and representative gamble distributions spanning gain, loss, and mixed domains.

For the high-resolution Lu2025 dataset, we construct 10 cross-validation folds and evaluate model performance across varying context lengths. Because each participant in Lu2025 completes a large number of trials (835–1025), we reserve 10\% of the training folds as a \textit{few-shot} pool from which context subsets are sampled. Analyses are performed under both few-shot and full-data settings. In addition, the risky–safe gamble design of Lu2025 enables direct estimation of certainty equivalents (see Section~\ref{sec:structural_analysis}).


The preregistered Psy2025 dataset is evaluated under the same protocol as HAB22 and is used to assess model generalization to a hybrid distribution of risky–safe and risky–risky gambles.

\subsubsection{Evaluation metrics}

Individual risky decision-making in our settings can be formulated as a classification problem. We evaluate predictive performance using both mean squared error (MSE) and negative log-likelihood (NLL).

\noindent \textbf{MSE.}  
MSE measures the average squared difference between the predicted probabilities and the true labels, which penalizes the predictions that deviate strongly from the true class. Formally, for a set of $N$ samples with true labels $\{y_i\}_{i=1}^N$ and predicted probabilities $\{\hat{y}\}_{i=1}^N$, the MSE is calculated as
\begin{equation}
    \text{MSE} = \frac{1}{N} \sum_{i=1}^{N} (y_i - \hat{y}_i)^2
\end{equation}

\noindent \textbf{NLL.}  
NLL evaluates the quality of probabilistic predictions by measuring the discrepancy between the predicted probability distribution and the observed labels. For classification tasks, it corresponds to the cross-entropy between the true distribution and the model outputs:
\begin{equation}
\text{NLL} = - \frac{1}{N} \sum_{i=1}^{N} \log P_\theta(y_i \mid x_i),
\end{equation}
where $P_\theta(y_i \mid x_i)$ denotes the probability assigned to the true class $y_i$ by the model. Lower MSE or NLL values indicate more accurate predictions and closer alignment with the true data distribution.

\subsubsection{Psychophysical interpretability and strucutral analysis}
\label{sec:structural_analysis}

To verify that the model captures the underlying cognitive processes rather than merely fitting statistical correlations, we reconstruct NCE curves and perform structural analysis in the embedding space.

\noindent \textbf{NCE curve reconstruction.}
To assess psychophysical interpretability, we reconstruct Normalized Certainty Equivalent (NCE) curves using the trials in the Lu2025 dataset \citep{lu2025exploring}. The NCE quantifies the certain payoff at which a participant is indifferent to a given risky option, normalized by the outcome magnitude to allow comparison across probabilities and individuals. The resulting NCE curves describe how objective probabilities and outcomes are transformed in subjective decision-making, reflecting individual risk attitudes.

Specifically, in Lu2025, for a fixed risky payoff ($H_A$) with varying probabilities ($p_{H_A}$), we estimate the Certainty Equivalent (CE) by fitting a logistic choice function to the model’s predicted choice probabilities between the risky option and a sure payoff ($H_B$). The CE is then normalized by $H_A$ ($\mathrm{NCE} = \mathrm{CE}/H_A$) to obtain the NCE curve. This procedure evaluates the model’s ability to recover human-like probability weighting and value distortion from limited data.

\noindent \textbf{Visualization of embedding structures.}
To evaluate the model's internal representation of decision strategies, we utilize Principal Component Analysis (PCA) on a synthetic probe dataset derived from the Pachur17 gamble set. First, we generate synthetic subjects based on five distinct strategy profiles: CPT-risky ($\alpha=2$, $\lambda=0.5$), CPT-safe ($\alpha=0.5$, $\lambda=4$), Expected Value (EV), Maximax, and Minimax. 
Then, we feed their decision sequences into the model using a context size of 10 trials and extract the 192-dimensional embeddings from the Transformer encoder outputs, before they are passed to the decoder
Finally, these embeddings are projected onto the first two principal components (PC1 and PC2) to visualize the relative separation and overlap of different strategy profiles in the latent projecting space.

%% file: 8_appendix_simple.tex
\section{Supplementary Methods}
\subsection{Algorithmic details of data synthesis}
\label{app:data_gen}

This appendix provides the technical specifications for the synthetic dataset generation pipeline, including the algorithms for gamble construction, the mathematical formulations of the psychological models, and the prior distributions used for agent simulation.

\subsubsection{Gamble generation algorithms}
As described in the main text, we employed two distinct procedures to generate risky-risky and risky-safe gamble pools. The detailed pseudocode is presented in Algorithm~\ref{algo_random_gamble_app} and Algorithm~\ref{algo_risky_gamble_app}.

\begin{algorithm}
\begin{spacing}{1.1}
\caption{Risky-Risky Gamble Generation}
\label{algo_random_gamble_app}
\begin{algorithmic}[1]
\Require None
\Ensure A gamble $G = (\mathrm{A}, \mathrm{B})$ 
\State $R \Leftarrow 
\begin{cases}
1, & \text{with probability } 0.9\\
8, & \text{otherwise }
\end{cases} 
$ \Comment{Sample the data range scaling factor $R$}
\State $\mathrm{EVA} \Leftarrow \mathrm{Uniform}(-10R, 30R)$ \Comment{Generate option A}
\State $\mathrm{pHA} \Leftarrow 
\begin{cases}
1, & \text{with probability } 0.25\\
\text{round}(\mathrm{Uniform}(0.05,0.95), 0.05), & \text{otherwise}
\end{cases}$
\State $(\mathrm{HA}, \mathrm{LA}) \Leftarrow \mathrm{Triangular}(-50R, \mathrm{EVA}, 120R)$ subject to 
$\mathrm{EVA} = \mathrm{pHA} \cdot \mathrm{HA} + (1-\mathrm{pHA}) \cdot \mathrm{LA}$
\State $\mathrm{EVB} \Leftarrow \mathrm{EVA} + \epsilon$, \quad $\epsilon \sim \mathrm{Uniform}(-20R, 20R)$ \Comment{Generate option B}
\State $\mathrm{pHB} \Leftarrow \text{round}(\mathrm{Uniform}(0.05,0.95), 0.05)$
\State $(\mathrm{HB}, \mathrm{LB}) \Leftarrow \mathrm{Triangular}(-50R, \mathrm{EVB}, 120R)$ subject to 
$\mathrm{EVB} = \mathrm{pHB} \cdot \mathrm{HB} + (1-\mathrm{pHB}) \cdot \mathrm{LB}$
\State \Return $G \Leftarrow \mathrm{(A=(HA, LA, pHA), B=(HB, LB, pHB))}$
\end{algorithmic}
\end{spacing}
\end{algorithm}

\begin{algorithm}
\caption{Risky-Safe Gamble Generation}
\label{algo_risky_gamble_app}
\begin{spacing}{1.1}
\begin{algorithmic}[1]
\Require Number of gambles $N$
\Ensure A set of gambles $\mathcal{G} = \{(\mathrm{A}, \mathrm{B}_i)\vert i=1, \dots, N\}$ with one risky option A and multiple safe options $\mathrm{B}_i$
\State $\mathrm{HA} \Leftarrow 
\begin{cases}
\mathrm{Uniform}(10,100), & \text{with probability } 0.6\\
\mathrm{Uniform}(10,400), & \text{with probability } 0.2\\
\mathrm{Uniform}(10,800), & \text{with probability } 0.2
\end{cases}$, rounded to 10  
\State $\mathrm{LA} \Leftarrow 0$, \quad $\mathrm{pHA} \Leftarrow \text{round}(\mathrm{Uniform}(0.05,0.95), 0.05)$
\State $\mathrm{EVA} \Leftarrow \mathrm{pHA} \cdot \mathrm{HA}$ \Comment{Generate option A (the risky option)}
\For{$i=1 \to N$} \Comment{Generate option B (the safe options)}
    \State $\mathrm{EVB}_i \Leftarrow \mathrm{linspace}(\max(1, \mathrm{EVA}-40), \min(\mathrm{EVA}+40, \mathrm{HA}-1),N)[i]$
    \State $\mathrm{HB}_i \Leftarrow \mathrm{EVB}_i$ , \quad $\mathrm{LB}_i \Leftarrow \mathrm{EVB}_i$
    \State $\mathrm{pHB}_i \Leftarrow 1$
\EndFor
\State \Return $\mathcal{G} \Leftarrow \{(\mathrm{A=(HA,0,pHA), B_\mathit{i}=(HB_\mathit{i},LB_\mathit{i},1)})\}_{i=1}^{N}$
\end{algorithmic}
\end{spacing}
\end{algorithm}

\subsubsection{Psychological model specifications}
\label{app:psych_models}
Psychological models used for synthetic data generation are listed in Table~\ref{Tab2}. 
For non-heuristic models (e.g., CPT), the subjective utility is computed by distorting payoffs $x$ and probabilities $p$. We utilized the following functional forms:

Subjective value function $u(x)$ captures the non-linear perception of gains and losses:
\begin{equation}
    u(x)=\mathrm{sign}(x) \cdot \lambda^{\mathbb{I}(x<0)} \cdot \vert x \vert^\alpha,
\end{equation}
where $\alpha$ governs the curvature (risk sensitivity) and $\lambda$ represents the loss aversion coefficient. $\mathbb{I}(\cdot)$ is the indicator function.

Probability weighting function $w(p)$ captures the distortion between objective probabilities and their subjective representation in risky choice. Here, we use a two‑parameter linear‑in‑logodds function \citep{gonzalez1999shape, zhang2012ubiquitous}, which can capture a wide range of behavioral patterns by flexibly adjusting curvature and elevation. Specifically,
\begin{equation}
w(p)=\frac{1}{1 + \exp(-\gamma \cdot \ln \dfrac{p}{1-p}-\delta_0)},
\end{equation}
where $\gamma$ controls the curvature of the weighting function (sensitivity to probability changes) and $\delta_0$ controls its overall elevation (optimism or pessimism in weighting)

\paragraph{Parameter priors:}

 To simulate a diverse population of subjects, parameters for each subject were sampled from the distributions detailed in Table~\ref{tab:param_priors}.

\begin{table}[!t]
\centering
\caption{\textbf{Risky decision-making models used for synthetic data generation}}
\label{Tab2}
\footnotesize
\setlength{\tabcolsep}{3.5pt}
\begin{tabularx}{\textwidth}{@{}>{\raggedright\arraybackslash}p{1.6cm}>{\raggedright\arraybackslash}p{4.2cm}>{\raggedright\arraybackslash}X@{}}
\toprule
\textbf{Category} & \textbf{Model} & \textbf{Function} \\
\midrule
\multirow[t]{11}{*}{Non-heuristic}
 & Expected utility maximization~\citep{bernoulli1738specimen}   & $\mathrm{U}(X)=\sum_{i=1}^2 p_i u(x_i)$ \\ \cmidrule(lr){2-3}
 & Subjective expected money~\citep{edwards1955prediction}       & $\mathrm{U}(X)=\sum_{i=1}^2 w(p_i) x_i$ \\ \cmidrule(lr){2-3}
 & Odds-based subjective weighted utility~\citep{karmarkar1978subjectively} & $\mathrm{U}(X)=\dfrac{\sum_{i=1}^2 w(p_i)u(x_i)}{\sum_{j=1}^2 w(p_j)}$ \\ \cmidrule(lr){2-3} 
 & Prospect theory~\citep{kahneman1979econ}               & $\mathrm{U}(X)=\sum_{i=1}^2 w(p_i) u(x_i)$ \\ \cmidrule(lr){2-3}
 & Cumulative prospect theory ~\citep{tversky1992advances}     & \scalebox{0.88}{$
            \begin{aligned}
            \mathrm{U}(X) = 
            \begin{cases}
            w(p_1) u(x_1) + (1 - w(p_1)) u(x_2), & \text{if } 0 \le x_2 \le x_1 \\
            w(p_1) u(x_1) + w(p_2) u(x_2), & \text{if } x_2 < 0 < x_1 \\
            (1 - w(p_2)) u(x_1) + w(p_2) u(x_2), & \text{if } x_2 \le x_1 \le 0
            \end{cases}
            \end{aligned}
            $} \\ \cmidrule(lr){2-3}
& Prospect theory w/ Wu et al.'s editing rule~\citep{wu2005testing} & $
            \begin{aligned}
            \mathrm{U}(X) = 
            \begin{cases}
            w(p_1) u(x_1-x_2) + u(x_2), & \text{if } 0 < x_1 \\
            u(x_1) + w(p_2) u(x_2-x_1), & \text{if } x_1 \le 0
            \end{cases}
            \end{aligned}
$ \\ \cmidrule(lr){2-3}
 & Relative expected loss minimization~\citep{edwards1956reward}         & $
             \begin{aligned}
             \mathrm{U}(X) = &\frac{1}{2} + \kappa \cdot \frac{2(\mathrm{A}(X) - A(Y))}{\mathrm{A}(X) + A(Y)}, \\
             &\text{where } \mathrm{A}(X) = \sum_{i=1}^{2} \sum_{j=1}^{2} p_i q_j \min(x_i - y_j, 0)
             \end{aligned}
$ \\ 

\midrule
\multirow[t]{7}{*}{Heuristic} 
 & Least likely~\citep{thorngate1980efficient} & $\mathrm{A}(X)=p_1$ \\ \cmidrule(lr){2-3}
 & Minimax~\citep{thorngate1980efficient} & $\mathrm{A}(X)=\mathrm{sign}(x_2-y_2)$ \\ \cmidrule(lr){2-3}
 & Maximax~\citep{thorngate1980efficient}  & $\mathrm{A}(X)=\mathrm{sign}(x_1-y_1)$ \\ \cmidrule(lr){2-3}
 & Minimax regret~\citep{thorngate1980efficient} & $\mathrm{A}(X)=\min(x_1-y_1, x_2-y_2)$ \\ \cmidrule(lr){2-3}
 & Most likely~\citep{thorngate1980efficient} & $\mathrm{A}(X)=\sum_{i=1}^2\left(\frac{1}{2}+\frac{1}{2}\mathrm{sign}(p_i-\frac{1}{2})\right)x_i$ \\ \cmidrule(lr){2-3}
 & Most probable winner~\citep{thorngate1980efficient} & $\mathrm{A}(X)=\sum_{i=1}^2\sum_{j=1}^2 p_i q_j\,\mathrm{I}(x_i>y_j)$ \\
 \cmidrule(lr){2-3}
 & Similarity model w/ power value~\citep{leland1994generalized}           & \scalebox{0.88}{$
\begin{aligned}
            \mathrm{A}(X) = &\Bigg(
            \mathrm{I}\bigg( \sum_{i=1}^{2} p_i u(x_i) - \sum_{j=1}^{2} q_j u(y_j) > \alpha \bigg)\\
            & - \mathrm{I}\bigg( \sum_{j=1}^{2} q_j u(y_j) - \sum_{i=1}^{2} p_i u(x_i) > \alpha \bigg)
            \Bigg) \times 4 \\
            &+ \mathrm{sign}\bigg(
            \mathrm{sign}(x_2 - y_2) + \mathrm{I}(x_2 = y_2)\mathrm{sign}(q_2 - p_2)\\
            &+ \mathrm{I}(x_1 \ge y_1)\mathrm{I}(p_1 \ge q_1)
            - \mathrm{I}(x_1 \le y_1)\mathrm{I}(p_1 \le q_1)
            \bigg) \times 2 \\
            &+ \mathrm{sign}\bigg( \mathrm{I}(x_2 - y_2 \ge \beta) - \mathrm{I}(y_2 - x_2 \ge \beta)  \\
            &+ \mathrm{I}(|x_2 - y_2| < \beta)\, \mathrm{sign}(q_2 - p_2)\, \mathrm{I}(|q_2 - p_2| \ge \frac{\delta}{2}) \\
            &+ \mathrm{I}(x_1 - y_1 > -\beta)\, \mathrm{I}(p_1 - q_1 > -\frac{\delta}{2}) \\
            &- \mathrm{I}(x_1 - y_1 < \beta)\, \mathrm{I}(p_1 - q_1 < \frac{\delta}{2})\bigg)
            \end{aligned}
$} \\
\bottomrule
\end{tabularx}
\footnotetext{Note: Models and their implementations were adapted from \cite{he2022wisdom}.}
\end{table}

\begin{table}[htbp]
\centering
\caption{\textbf{Prior distributions for psychological model parameters used in synthetic subject generation}}
\label{tab:param_priors}
\begin{tabularx}{\textwidth}{l>{\raggedright\arraybackslash}p{4cm}>{\raggedright\arraybackslash}p{4.5cm}l}
\toprule
\textbf{Parameter} & \textbf{Description} & \textbf{Prior Distribution} & \textbf{Bounds} \\ \midrule
$\alpha$ & Value curvature & $\mathcal{N}(\mu = 0.9, \sigma = 0.4)$ & $[0, 4]$ \\
$\lambda$ & Loss aversion & $\mathcal{N}(\mu = 2, \sigma = 2)$ & $[0, 10]$ \\
$\gamma$ & Probability curvature & $\mathcal{N}(\mu = 0.8, \sigma = 1)$ & $[0, 4]$ \\
$\delta_0$ & Probability elevation & $\mathcal{N}(\mu = 0, \sigma = 1)$ & $[-4, 4]$ \\
$T$ & Softmax temperature & $\mathcal{N}(\mu = 1, \sigma = 1)$ & $[0.1, 5]$ \\
$\mu$ & Heuristic error rate & $0.2 \cdot \mathrm{Beta}(\alpha = 0.5, \beta = 5)$ & $[0, 0.2]$ \\ \bottomrule
\end{tabularx}
\end{table}

\subsubsection{Feature descriptions} 

Table~\ref{Tab:ap_features} details the input features extracted for each gamble trial, with nomenclature and definitions adopted from \citep{plonsky2025predicting}. To maximize computational efficiency, we excluded intensive BEAST-derived metrics, retaining only rapidly computable ``Naive'' features (analytical) and ``Simulation-based'' features (derived from 10000 Monte Carlo sampling rounds).

\begin{table}[ht]
\centering
\caption{\textbf{Feature definitions for decision-making tasks}}
\label{Tab:ap_features}
\begin{tabularx}{\textwidth}{l l >{\raggedright\arraybackslash}X}
\toprule
\textbf{Category} & \textbf{Feature} & \textbf{Description} \\
\midrule
\multirow[t]{10}{*}{Naive}  
 & diffEV   & Difference between EVB and EVA. \\
 & diffSD   & Difference between the standard deviation of the distribution of option B and that of option A. \\
 & diffMins  & Difference between LB and LA. \\
 & diffMaxs  & Difference between HB and HA. \\
 & diffUV  & Difference between EVB and EVA, when the probability distributions of options A and B are treated as uniform distributions. \\
 & diffSignEV  & Difference between EVB and EVA, when all payoffs of options A and B are sign transformed. \\
 & SignMax  & The sign of the maximum payoff among all possible payoffs of options A and B. \\
 & RatioMin  & A comparison between LB and LA: assigned a value of 1 when LB equals LA, a value of 0 when LB and LA have opposite signs; in all other cases, computed as $\mathrm{LB} (1-\mathrm{pHB})-\mathrm{LA} (1-\mathrm{pHA})$. \\
 & Dom  & Dominance relationship between options A and B: 1 if B dominates A, -1 if A dominates B, 0 if no dominance exists. \\
\midrule
\multirow[t]{3}{*}{Simulation-based} 
 & pBet\_Unbiased1 & Difference in simulated relative frequency of B providing a better payoff than A in all sampling rounds. \\
 & pBet\_Uniform & Difference in simulated relative frequency of B providing a better payoff than A in all sampling rounds, when the probability distributions of options A and B are treated as uniform distributions. \\
 & pBet\_Sign1 &  Difference in simulated relative frequency of B providing a better payoff than A in all sampling rounds, when all payoffs of options A and B are sign transformed. \\
\bottomrule
\end{tabularx}
\footnotetext{Note: Computation methods apply specifically to the synthetic dataset structure used in this study. Variations in basic gamble configurations may require procedural adjustments.}
\end{table}

\subsection{Psychometric curve reconstruction (NCE)}
\label{sec::fitting_method}
In the NCE curve fitting phase, our objective is to characterize how the utility of a payoff changes as its associated probability changes. To this end, the corresponding gamble dataset should be risky-safe, which could be succinctly represented as $\mathcal{D}=\{(\mathrm{HA}, \mathrm{pHA}, \mathrm{HB})\}$ (Option A is the risky option with LA fixed at 0, while B is the safe option with pHB fixed at 1). Within this dataset, the fixed HA is paired with multiple pHA, and each (HA, pHA) pair is associated with multiple HB. 

\begin{algorithm}[h]
\caption{NCE curve fitting}
\label{alg:fit_uha}
\begin{algorithmic}[1]
\Require Gambles $\mathcal{D}=\{(\mathrm{HA, pHA, HB})\}$, decision model $f$
\Ensure NCE curve $NCE(\mathrm{pHA})$

\State $\mathcal{R} \Leftarrow \emptyset$ \Comment{Store discrete $(NCE, \mathrm{UA})$ pairs}

\For{each $\mathrm{pHA}$}
    \State $\mathcal{H} \Leftarrow \{ \mathrm{HB \mid (HA, pHA, HB)} \in\mathcal{D} \}$ \Comment{Collect all HB values with a specific $\mathrm{pHA}$}
    
    \State Define $Prob_A(\mathrm{UA,HB},b) = \dfrac{1}{1 + \exp(-b(\mathrm{UA - HB}))}$
    \State $(\mathrm{UA}, b) \Leftarrow \arg\min_{(\mathrm{UA},b)} \sum_{HB \in \mathcal{H}} \big(f(\mathrm{HA, pHA, HB}) - Prob_A(\mathrm{UA,HB},b)\big)^2$
    \State $NCE \Leftarrow \mathrm{\dfrac{UA}{HA}}$ 
    \State $\mathcal{R} \Leftarrow \mathcal{R} \cup \{(\mathrm{pHA}, NCE)\}$
\EndFor

\State Sort $\mathcal{R}$ by pHA

\State Fit smooth curve $NCE(\mathrm{pHA})$ via spline interpolation

\State \Return $NCE(\mathrm{pHA})$
\end{algorithmic}
\end{algorithm}

By testing the decision model $f$ on the subset corresponding to a given (HA, pHA) combination, we computed the utility UA through parameter fitting. After that, we normalized UA to $NCE$ ($NCE=\mathrm{UA}/\mathrm{HA}$) to emphasize the relative fluctuation. The set of pairs $\{(\mathrm{pHA}, NCE)\}$ could be used to generate a curve by spline interpolation, enabling us to characterize the relationship between pHA and NCE under a fixed payoff. Specifically, in Lu2025, the value set of HA is $\{25, 50, 75, 100, 150, 200, 400, 800\}$. For each HA, the associated probabilities pHA take values from $\{0.05, 0.25, 0.5, 0.75, 0.95\}$. Each (HA, pHA) pair is matched with 10 distinct HB. Accordingly, the NCE curve for each HA can be fitted using 5 data points, and we can plot 8 distinct curves per subject. 

In the UA fitting phase, we first defined a function that maps option utilities to choice probabilities, and then fitted its parameters, including UA, to the actual choice probabilities generated by the decision model $f$. Based on UA and sure outcome HB, we defined the choice probability of option A as
\begin{equation}
    Prob_A(\mathrm{UA, HB},b) = \frac{1}{1 + \exp(-b(\mathrm{UA} - \mathrm{HB}))},
\end{equation}
where $b$ represents the subject's decision sensitivity, with larger values indicating more deterministic or extreme choice patterns. In our setup, option B was consistently a safe option with outcome HB. The fitted UA therefore represents the value at which the subject is equally likely to choose option A or option B, i.e., it corresponds to the certainty equivalent (CE) of  option A.

Through the decision model $f$, we obtained the target probabilities $f(\mathrm{HA, pHA, HB})$. Subsequently, we employed the Trust Region Reflective (TRF) algorithm \cite{coleman1996interior} to optimize the function’s parameters, $\mathrm{UA}$ and $b$, so as to minimize the difference between $Prob_A$ and $f(\mathrm{HA, pHA, HB})$. The pseudocode of the whole procedure is provided in Algorithm~\ref{alg:fit_uha}.

\subsection{Mixture-of-Experts (MoE) extension}
\label{moe-lora}
To verify that our framework essentially learns distinct strategies for different contexts rather than relying on a single heuristic, we conducted a supplementary analysis using a Mixture-of-Experts (MoE) probing architecture, PsyPFN-MoE, which augments the PsyPFN with an MoE-LoRA module. 
PsyPFN provides general decision-making predictions, whereas MoE-LoRA allows the model to flexibly capture heterogeneous decision patterns in the input data.  MoE-LoRA operates on the FFN layers of the transformers in the foundational model. It introduces multiple expert modules, namely LoRA parameter matrices per layer, along with a router. During forward propagation, the router selects a subset of experts, whose outputs are combined via a weighted average and added to the corresponding FFN output to produce the final prediction. 

\subsubsection{Model architecture}

\begin{figure}[!h]
\centering
\includegraphics[width=1.0\textwidth]{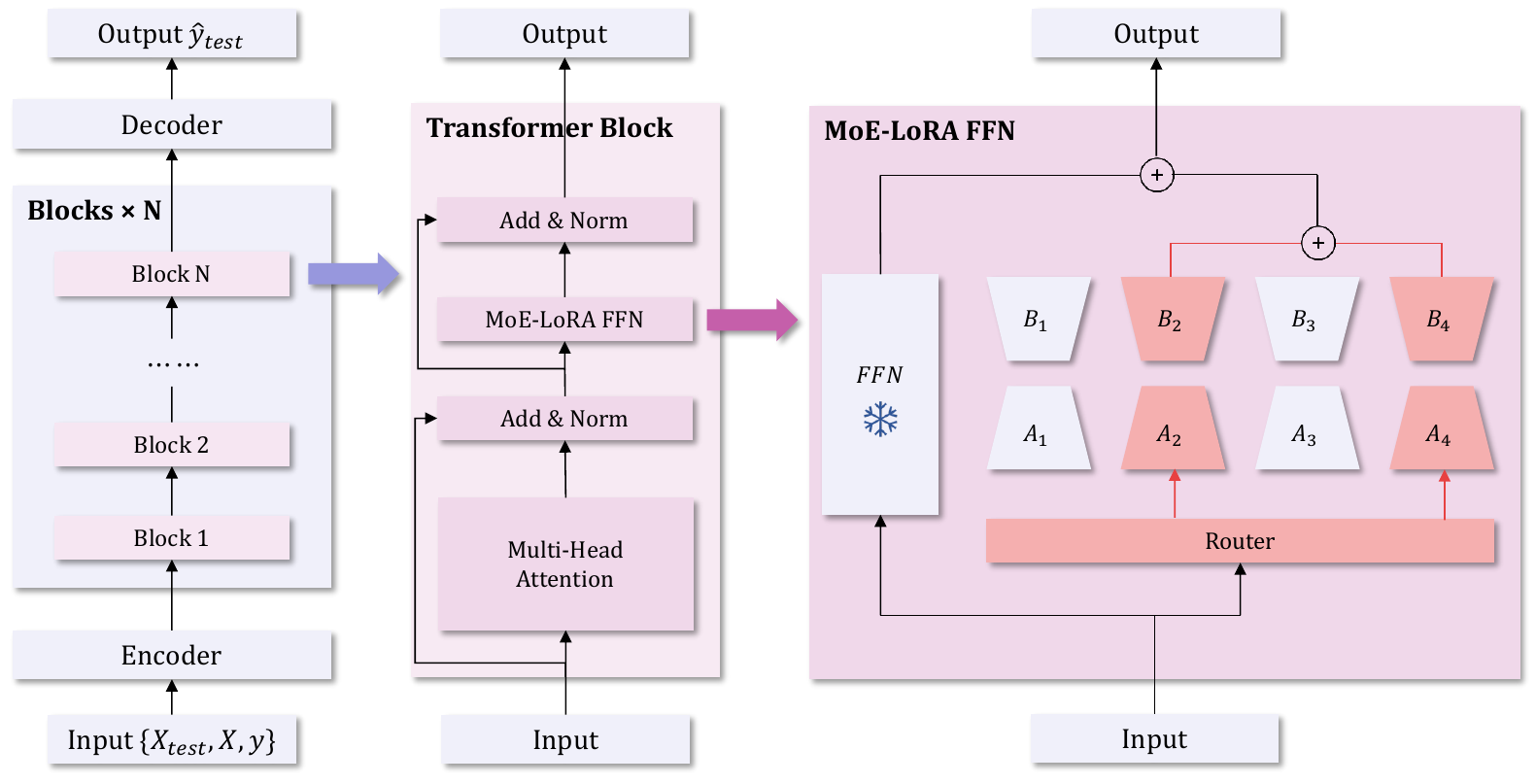}
\caption{\textbf{Framework of PsyPFN-MoE.}}\label{framework}
\end{figure}

We incorporate the concept of Mixture-of-Experts (MoE) \citep{jacobs1991adaptive, fedus2022switch, lepikhin2020gshard} in PsyPFN-MoE. The original MoE framework replaces the FFN layer in the each transformer block with multiple structurally identical but parametrically distinct FFN layers, and appends a router to direct inputs to these experts. In this way, the router acquires the ability to perceive data-specific patterns, while experts can specialize in particular types of inputs, thereby substantially improving scalability. However, directly replacing the FFN layer with MoE not only incurs considerable training costs but also risks catastrophic forgetting when fine-tuning the model on new datasets. To address this, we introduce the Low-Rank Adaptaion (LoRA)~\citep{hu2022lora} module to the FFN, and deploy the MoE in the LoRA parameters.

LoRA introduces a low-rank decomposition structure, which updates only a small subset of parameters during the finetuning process, thereby substantially reducing computational cost. Formally, consider a linear layer in an FFN with parameters $W_0 \in \mathbb{R}^{m\times d}$ and input vector $x\in \mathbb{R}^d$, which performs the transformation $y = W_0x$. LoRA augments $W_0$ with a low-rank parameter $\Delta W$ defined as $\Delta W=BA$, where $A\in\mathbb{R}^{r\times d}, B \in \mathbb{R}^{m \times r}, r \ll \min(m, d)$, and modifies the transformation to:
\begin{equation}
    y = W_0x+\Delta Wx = W_0+BAx.
\end{equation}
Throughout the finetuning process, LoRA fixes $W_0$ and only updates $\Delta W$.

MoE-LoRA replaces the single $\Delta W$ in LoRA with a set of $\Delta W$ matrices, each treated as an individual expert. Fig.~\ref{framework} demonstrates the framework of MoE-LoRA. Consider a MoE setup with $E$ experts and $k$ activated experts per input, the set of experts can be formalized as $\{B_1A_1, B_2A_2, \cdots, B_EA_E\}$. Furthermore, the MoE router is denoted by $g(x)$ with the weight $U$. 

During forward propagation, the router first computes an activation score for each expert based on the input data $x$ as
\begin{equation}
    g(x)=\mathrm{softmax}(Ux),\quad g_i\ge0, \sum_{i=0}^{E}g_i=1.
\end{equation}

Based on the scores of all experts, we can obtain the indices of the top $k$ experts, denoted by $S(x) \subseteq \{1, 2, \cdots, E\}$. The scores are then sparsified across all experts as
\begin{equation}
    \hat{g_i}=
    \begin{cases}
        \displaystyle \frac{g_i}{\sum_{j\in S(x)}g_j} & i \in S(x) \\
        0, & i \notin S(x)
    \end{cases}.
\end{equation}

Subsequently, using the sparsified scores, we compute a weighted combination of the outputs from all activated LoRA branches, then add this result to the output of the original FFN, which is calculated as
\begin{equation}
    y = W_0x + \sum_{i \in S(x)} \hat{g_i}\Delta W_i x
    = W_0x + \sum_{i \in S(x)} \hat{g_i}B_iA_i x.
\end{equation}

Additionally, to address potential training instabilities from the multiple experts optimization, we follow the previous work~\citep{sun2025a} to apply Riemannian preconditioning to the MoE-LoRA optimizer, and reformulate the MoE-LoRA weighted computation as $\sum_{i \in S(x)}\bigg(\sqrt{\hat{g_i}}B_iA_i x+\mathrm{sg}((\hat{g_i}-\sqrt{\hat{g_i}})B_iA_ix)\bigg)$, where $\text{sg}(\cdot)$ indicates a stop-gradient operation. This approach enhances the robustness of the finetuning process. 

In practice, PsyPFN comprises 12 transformer layers, each containing 2 FFN sublayers. We implanted the MoE-LoRA branch within these FFNs. Specifically, in LoRA configuration, the rank of the parameter matrices was set to 4, with a scaling factor of 16 and a dropout rate of 0.05. For each pair of parameter matrices $\{A, B\}$, the number of experts was set to 4, with 2 experts activated per routing by the router. Each $A$ was initialized using Kaiming initialization, while $B$ was initialized to zeros.

\subsubsection{MoE-LoRA adaptation pipeline}

PsyPFN-MoE performs MoE-LoRA adaptation based on the trained PsyPFN. Through training the router and multiple LoRA experts, it strengthens PsyPFN-MoE's ability to better perceive the latent decision-making patterns.

Datasets for MoE-LoRA adapation were sampled from the risky-risky and risky-safe datasets as before. Because MoE-LoRA fine-tuning proceeded more slowly, the sampling step size $R$ was set to 0.2. 

Since the MoE-LoRA computation manually scales the score and gradient of each expert, thereby amplifying the optimization of experts with smaller scores, we already indirectly mitigated the load balancing issue. Consequently, only the Cross-Entropy loss was employed as the loss function. We used the AdamW optimizer with Riemannian preconditioning in \citep{sun2025a} for optimization. Riemannian preconditioning scales the LoRA matices gradients $\mathrm{grad}_A$ and $\mathrm{grad}_B$, explicitly adjusting both their direction and magnitude to align with the low-rank structure of LoRA:
\begin{equation}
    \mathrm{grad}_A^\mathrm{scaled}=(BB^T+\lambda I)^{-1}\mathrm{grad}_A, \quad \mathrm{grad}_B^\mathrm{scaled}=(AA^T+\lambda I)^{-1}\mathrm{grad}_B,
\end{equation}
where $\lambda I$ is a regularization term. In our method, $\lambda$ was set to $1\times10^{-6}$. The learning rate was set to $1\times10^{-5}$ with a linear learning rate scheduler with decay.  

The adapation process was run for 10 epochs. It was conducted on the same hardware platform as PsyPFN training, requiring a total of 12 hours to complete.

\newpage
\section{Supplementary Results}\label{apprendix2}
\subsection{Detailed performance analysis}
\subsubsection{Performance of all models on 7 HAB22 subsets}
\label{apprendix1}

\begin{figure}[thbp]
\centering
\includegraphics[width=0.88\textwidth]{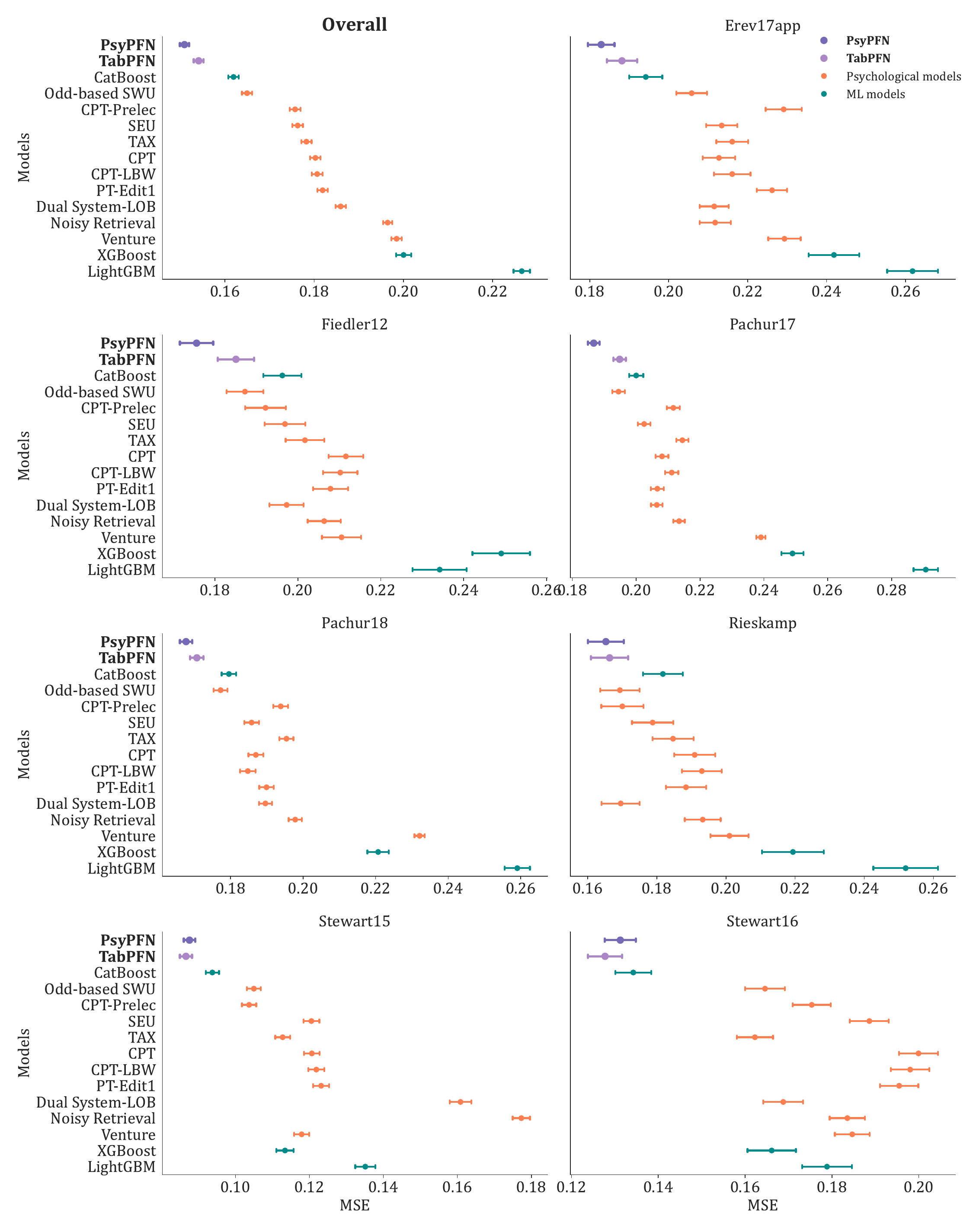}
\caption{\textbf{Performance on the HAB22 dataset with the whole training set.} We ranked the models based on their overall MSE scores, and then applied this ranking order consistently across the plots of its 7 subsets. }\label{4_ratio_1}
\end{figure}

\begin{figure}[htbp]
\centering
\includegraphics[width=0.88\textwidth]{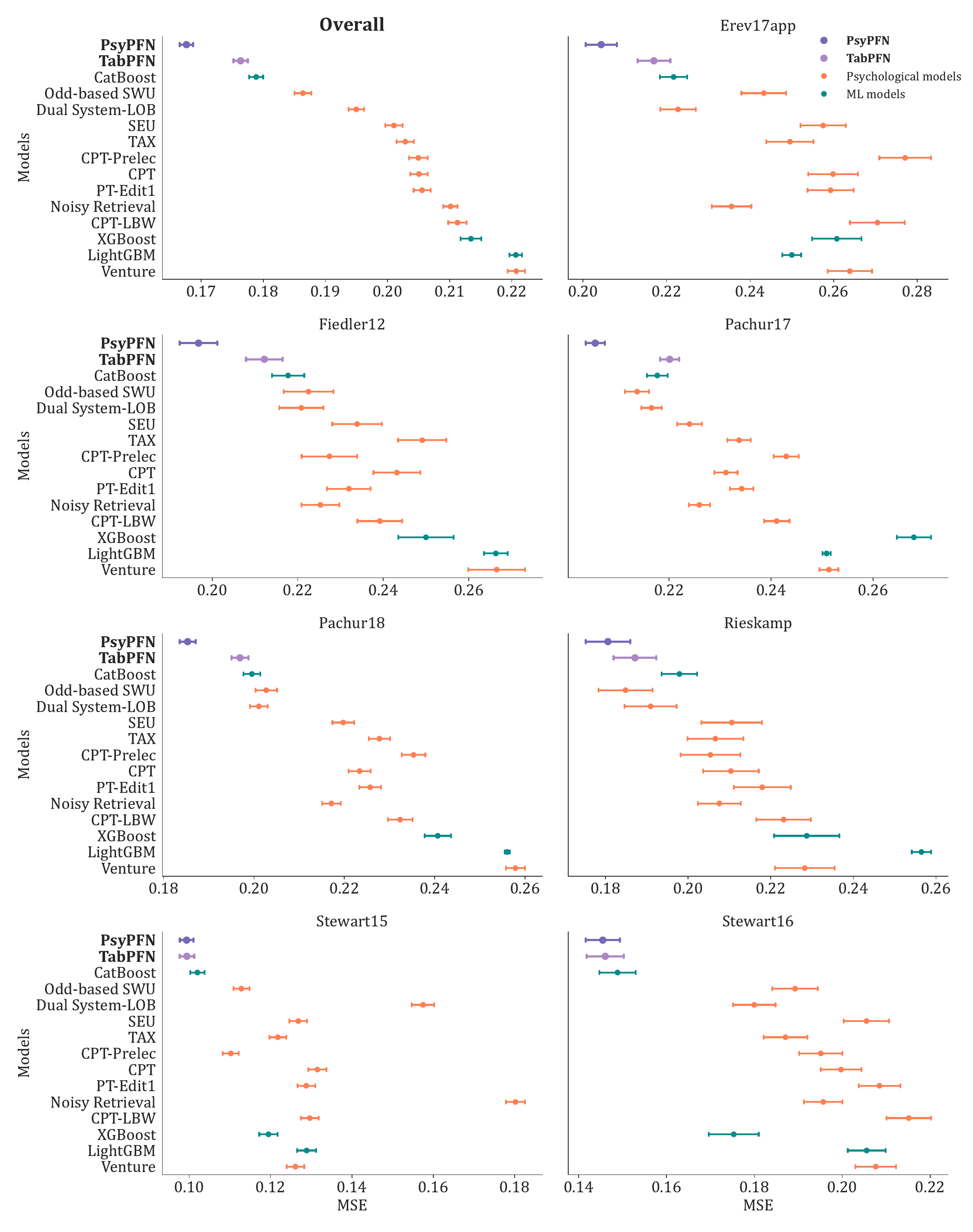}
\caption{\textbf{Performance on the HAB22 dataset with 40\% training set.}}\label{4_ratio_0.4}
\end{figure}

Fig.~\ref{4_ratio_1} and Fig.~\ref{4_ratio_0.4} present the MSE performance of all models across 7 experiments in the HAB22 dataset. Fig.~\ref{4_ratio_1} corresponds to the whole training set, while Fig.~\ref{4_ratio_0.4} corresponds to 40\% of the training set.

We observed that, in a few subsets, such as Stewart15 and Stewart16, the decision data distributions were more distant from those in other subsets. 
Therefore, PsyPFN learned little from them, exhibiting the negative transfer.

\subsubsection{Performance of all models on Lu2025}

\begin{figure}[!h]
\centering
\includegraphics[width=0.80\textwidth]{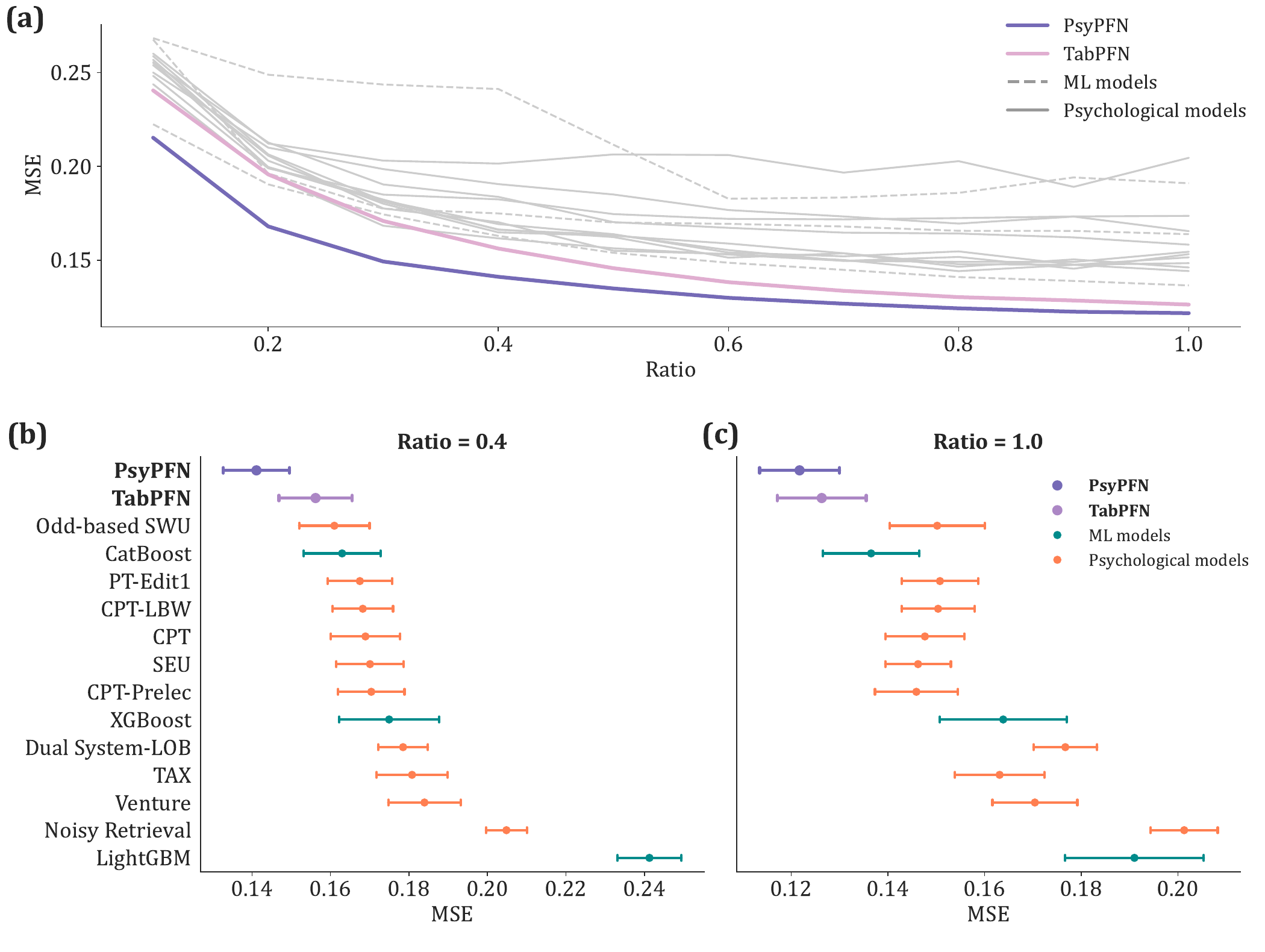}
\caption{\textbf{Performance on the Lu2025 dataset with the few-shot training set.}  \textbf{a}, The MSE curves. \textbf{b,c,} Results at training ratios of 0.4 and 1.0 (10\% of total trials).}\label{8_lu2025_all_model_1.0_fewshot_all_model}
\end{figure}

\begin{figure}[!h]
\centering
\includegraphics[width=0.80\textwidth]{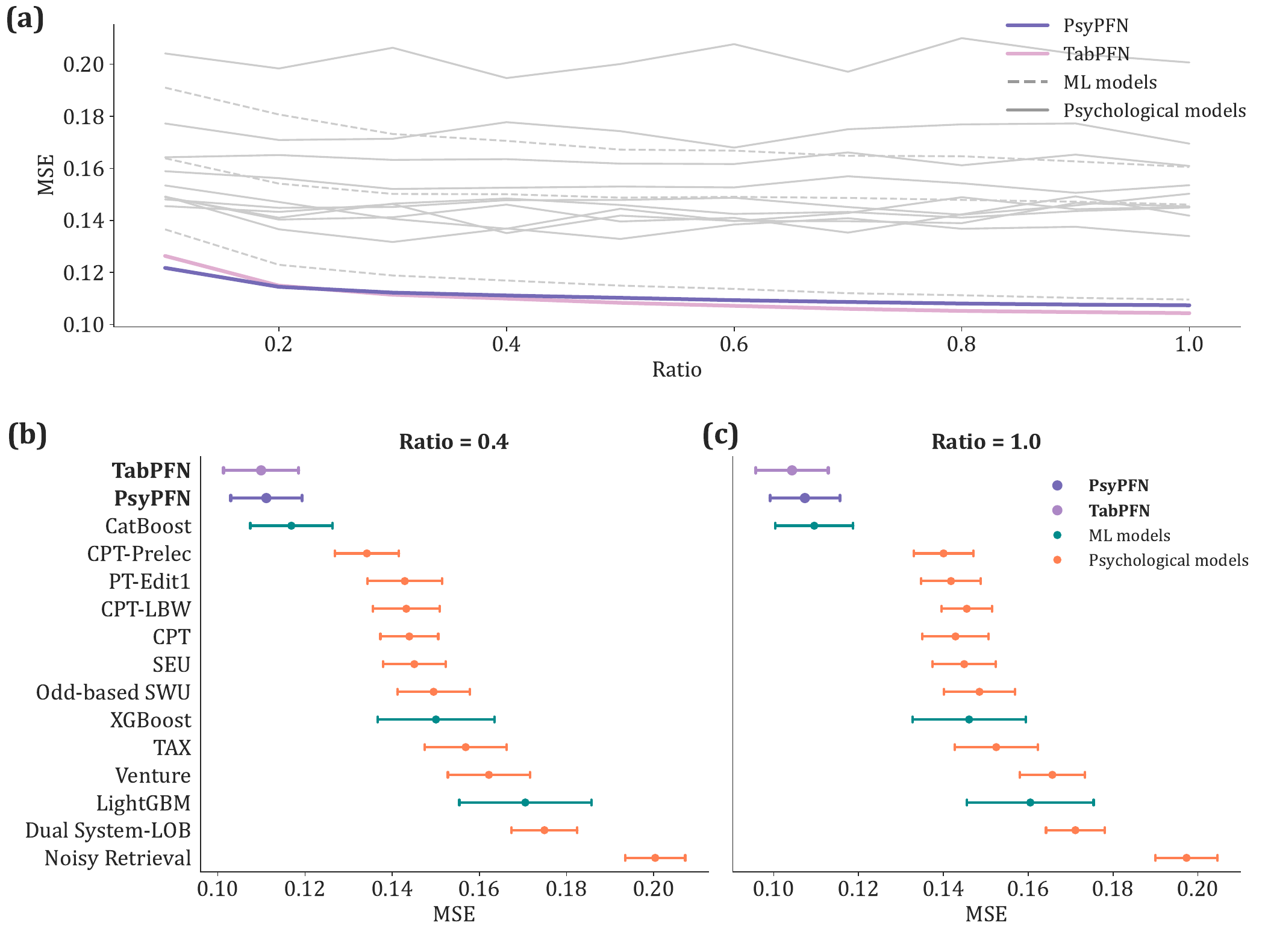}
\caption{\textbf{Performance on the Lu2025 dataset with the full training set.}  \textbf{a}, The MSE curves. \textbf{b,c,} Results at training ratios of 0.4 and 1.0.}\label{8_lu2025_all_model_1.0_all_model}
\end{figure}

Fig.~\ref{8_lu2025_all_model_1.0_fewshot_all_model} present the MSE performance comparison of all models on the few-shot Lu2025 dataset. The corresponding results on the full training set are in Fig.~\ref{8_lu2025_all_model_1.0_all_model}.

Analyzing the Lu2025 dataset itself, we observed that its gambles consist exclusively of risky gambles, exhibiting a distribution akin to the Stewart15 and Stewart16 subsets of HAB22. Consequently, the absolute MSE values PsyPFN were more closely aligned with those of these subsets. Moreover, because risky gambles more effectively reflected subjects’ decision-making patterns, which indicated ease of fitting, the MSE scores were lower than the corresponding results for HAB22 subsets containing more random choices, such as Pachur17 and Erev17app.

\subsubsection{Performance comparison between PsyPFN-MoE and other models}

Table \ref{psypfn-moe} presents the performance comparison between PsyPFN-MoE, the standard PsyPFN, and TabPFN across all evaluation benchmarks (HAB22, Psy2025, and Lu2025). We observed that the MoE variant achieves predictive accuracy comparable to the standard architecture, suggesting that the foundational PsyPFN already possesses sufficient representational capacity for these tasks. However, the primary utility of the MoE structure lies in its explicit routing mechanism. By analyzing the expert activations, we use PsyPFN-MoE as a diagnostic probe in Appendix \ref{MoE_analysis} to investigate whether the model internally disentangles and routes information based on latent task structures.

\renewcommand{\arraystretch}{1.25}
\begin{table}[ht]
\caption{\textbf{MSE and NLL scores of PsyPFN-MoE and other models on decision-making datasets}}
\label{psypfn-moe}
\begin{tabularx}{\textwidth}{p{1.5cm}p{2.2cm}>{\centering\arraybackslash}X>{\centering\arraybackslash}X>{\centering\arraybackslash}X>{\centering\arraybackslash}X} \toprule
\multirow{2}{*}{\textbf{Dataset}}        & \multirow{2}{*}{\textbf{Model}} & \multicolumn{2}{c}{\textbf{MSE}} & \multicolumn{2}{c}{\textbf{NLL}} \\ \cmidrule(lr){3-4}  \cmidrule(lr){5-6}
                                &                                 & Ratio=0.4  & Ratio=1.0  & Ratio=0.4  & Ratio=1.0  \\ \midrule
\multirow{3}{*}{HAB22}          & TabPFN                          & 0.1763           &  0.1541          &  0.5278          & 0.4674           \\
                                & PsyPFN                          & 0.1676           &  0.1509          &  0.5073          & 0.4582           \\
                                & \cellcolor{gray!20}\textbf{PsyPFN-MoE}                      & \cellcolor{gray!20}\textbf{0.1675}           &  \cellcolor{gray!20}\textbf{0.1504}          &  \cellcolor{gray!20}\textbf{0.5062}          & \cellcolor{gray!20}\textbf{0.4566}           \\ \midrule
\multirow{3}{*}{Psy2025}        & TabPFN                          & 0.1679           &  0.1402          &  0.5322          & 0.4370           \\
                                & PsyPFN                          & 0.1519           &  0.1297          &  0.4906          & 0.4091           \\
                                & \cellcolor{gray!20}\textbf{PsyPFN-MoE}                      & \cellcolor{gray!20}\textbf{0.1515}           &  \cellcolor{gray!20}\textbf{0.1292}          &  \cellcolor{gray!20}\textbf{0.4886}          & \cellcolor{gray!20}\textbf{0.4070}           \\ \midrule
\multirow{3}{*}{\shortstack[l]{Lu2025\\(few-shot)}} & TabPFN                          &  0.1561          &  0.1263          & 0.4824           &  0.3973          \\
                                & PsyPFN                          & 0.1411           &  0.1217          &  0.4565          & 0.3865           \\
                                & \cellcolor{gray!20}\textbf{PsyPFN-MoE}                      & \cellcolor{gray!20}\textbf{0.1404}           &  \cellcolor{gray!20}\textbf{0.1212}          &  \cellcolor{gray!20}\textbf{0.4507}          & \cellcolor{gray!20}\textbf{0.3833}           \\ \midrule 
\multirow{3}{*}{\shortstack[l]{Lu2025\\(full)}}         &  \cellcolor{gray!20}\textbf{TabPFN}                          & \cellcolor{gray!20}\textbf{0.1099}           &  \cellcolor{gray!20}\textbf{0.1043}          &  \cellcolor{gray!20}\textbf{0.3462}          & \cellcolor{gray!20}\textbf{0.3290}           \\
                                & PsyPFN                          & 0.1111           &  0.1073          &  0.3492          & 0.3373           \\
                                & PsyPFN-MoE                      & 0.1105           &  0.1070          &  0.3473          & 0.3361         \\ \bottomrule 
\end{tabularx}
\footnotetext{For each evaluation metric, the best-performing model score is highlighted in bold with a gray background for emphasis.}
\end{table}

\subsection{Emergent psychophysics validation}
\label{NCE_appendix}

\subsubsection{Accurate measurement of NCE curves}

We performed a more detailed analysis of TabPFN and PsyPFN by varying pHA, HA, and the training ratio, in order to examine how each factor influences the models’ ability to approximate human subjective perception. At the population level, the NCE curves only depict the mean NCE and its standard error, which discard substantial information. To address this, we analyzed the NCE distributions behind. Specifically, for a given variable, for example, HA, we extracted the corresponding NCE values across 21 subjects for all combinations of pHA and ratios, then calculated the mean value across these combinations to marginalize other factors, which would yield an NCE distribution of 21 subjects for assessment. 

Additionally, aside from the training ratio itself, we found that for HA and pHA, the NCE curves of excessively small ratios fluctuated too intensely, which could interfere with the analysis of the statistics. Accordingly, we adopted the minimum ratio for NCE curves of TabPFN and PsyPFN to stabilize, namely 0.4, and restricted the analysis to NCE data with $\mathrm{ratio} \ge 0.4$.

\begin{figure}[!h]
\centering
\includegraphics[width=1.0\textwidth]{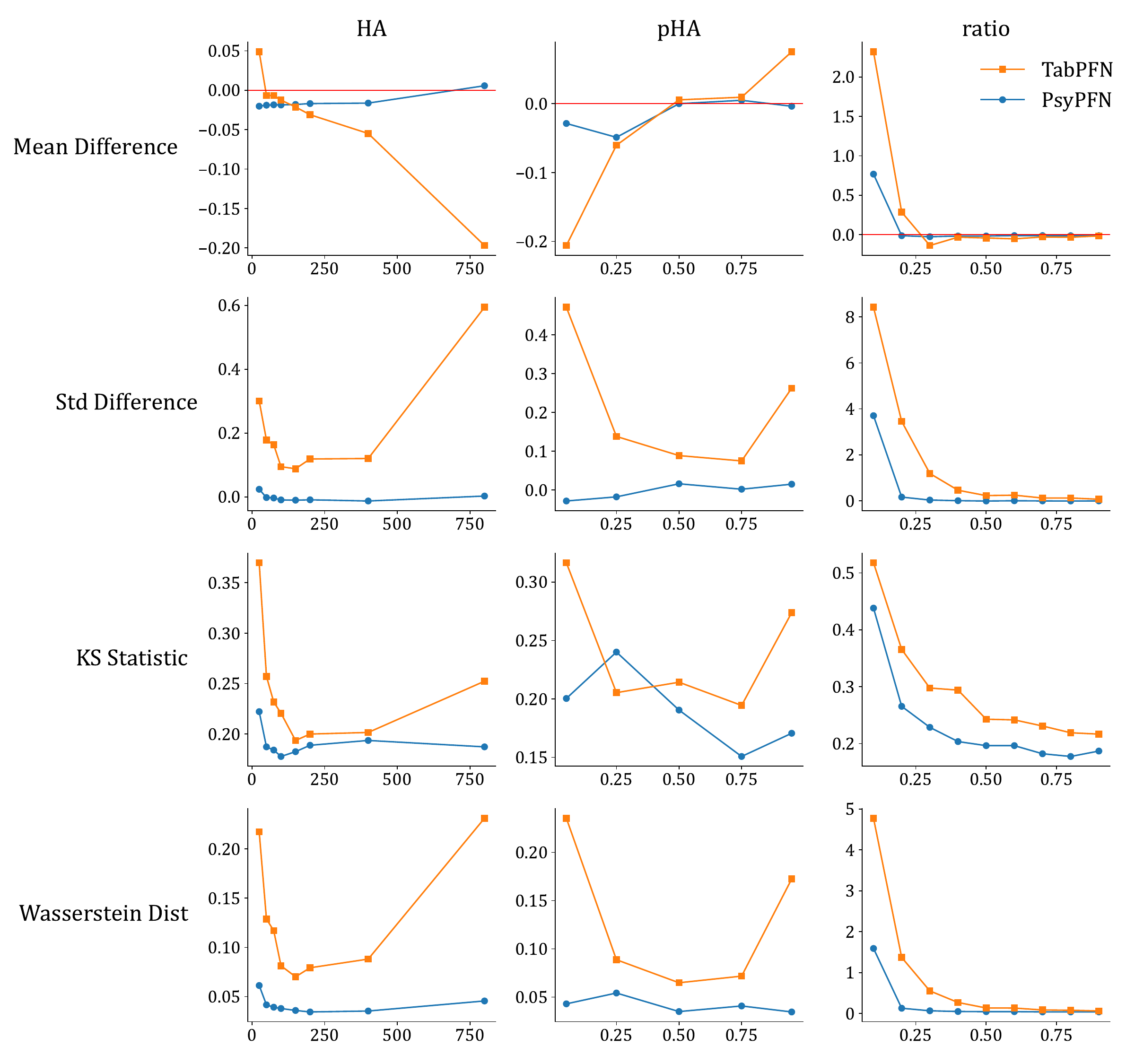}
\caption{\textbf{Differences between the NCE distributions of TabPFN and PsyPFN relative to the ground truth.}  To clearly illustrate the trend of mean difference, a red line was drawn on the X-axis, highlighting both the direction of NCE variation and the comparative results of TabPFN and PsyPFN. }\label{analysis_of_all}
\end{figure}

Evaluation was performed using the difference in means, difference in standard deviations, the Kolmogorov-Smirnov (KS) statistic and the Wasserstein distance. In all cases, values closer to 0 indicate greater similarity between distributions, and thus a better model capacity. Specifically, When evaluating the mean difference, negative values may arise, indicating that the model’s predicted NCE shifts from being overestimated to underestimated. The evaluation results are in Fig.~\ref{analysis_of_all}.

\subsubsection{HA as the variable}
Prospect theory suggests that, individuals tend to overestimate smaller payoffs and underestimate larger ones. For a payoff $\mathrm{HA}>0$, the utility function can be represented as $u(\mathrm{HA})=\mathrm{HA}^\alpha, \alpha \in (0,1)$. Consequently, the NCE curves in Fig.~\hyperref[fig:nce_curves]{\ref*{fig:nce_curves}a} for smaller HA values typically lay above those for larger HA. In Fig.~\ref{analysis_of_all}, TabPFN exhibited a pattern of an initial overestimation and subsequent underestimation of NCE as HA increased, which resulted in a rise followed by a decline in the KS statistic between the TabPFN and ground-truth NCE distributions. 

Furthermore, the largest error was at the HA of 800, in Fig.~\hyperref[fig:nce_curves]{\ref*{fig:nce_curves}b}, this was manifested by TabPFN’s NCE curve of $\mathrm{HA} = 800$ lying below the ground truth. It reflected a more pronounced underestimation of larger payoffs and, consequently, a greater tendency toward extreme predictions. By contrast, PsyPFN maintained stable means as HA varied, while achieving markedly superior performance in terms of variance, KS statistic, and Wasserstein distance. These findings indicated that PsyPFN could accurately model human subjective perception under varying HA.

\subsubsection{pHA as the variable} 

Fig.~\ref{analysis_of_all} shows that, TabPFN exhibited a pattern of an initial underestimation and subsequent overestimation of NCE as pHA increased, with the largest errors occurring at $\mathrm{pHA} = 0.05$ and $\mathrm{pHA} = 0.95$. At intermediate pHA values, the mean difference predicted by TabPFN was comparable to that of PsyPFN, yet its variance remained substantially higher. As a result, TabPFN generally performed worse than PsyPFN with respect to the KS statistic and Wasserstein distance. 

Besides, according to the ground truth, TabPFN’s NCE predictions revealed that the model underestimated the small probabilities that humans typically overweight, and overestimated the large probabilities that humans typically underweight. Consequently, TabPFN produced smoother NCE curves, making it less capable of capturing the probability distortion inherent in human risky decision-making data.

Comparing the results with HA and pHA as varying factors, we found that TabPFN was more sensitive to extreme payoffs than to extreme probabilities. We attributed this to the intrinsic data distribution of the Lu2025 dataset: the training data spanned a wide range of HA values, where subjects tended to undervalue the extremely large payoffs, and most exhibited substantial behavioral heterogeneity. Such patterns made payoff distortions relatively easy to learn. However, in the few-shot training setting, where limited data provided little prior knowledge, TabPFN tended to overfit and amplify these distortions in its NCE predictions. By contrast, pHA values were relatively sparse and restricted to a narrow range, which were not sufficiently extreme to trigger distortions. As a result, subjects displayed less pronounced behavioral deviations, and TabPFN, lacking sufficient training examples, failed to capture the complex probability weighting functions underlying human decision-making. In contrast, PsyPFN benefited from decision data priors, which allowed it to integrate general decision-making patterns with subject-specific behaviors, thereby extract more robust and specific representations of individual cognition.

\subsubsection{Ratio as the variable} 
As the training ratio increased and more data became available, TabPFN leveraged in-context learning to more effectively capture subjects’ decision patterns, thereby yielding more accurate predictions. As shown in Fig.~\ref{analysis_of_all}, with increasing ratio, all evaluation metrics for TabPFN improved, and by ratios of 0.4–0.5, except the KS statistic, other metrics converged and approached those of PsyPFN. In contrast, PsyPFN’s metrics converged earlier, at ratios of 0.2–0.3, demonstrating its stronger few-shot learning capability relative to TabPFN. Moreover, under the KS statistic, PsyPFN consistently outperformed TabPFN, indicating that PsyPFN’s NCE distributions remained closer in shape to the ground truth.

\subsection{Latent strategy specialization in PsyPFN-MoE}
\label{MoE_analysis}
To further investigate the capacity of PsyPFN to perceive diverse decision-making patterns, we employed MoE-LoRA to facilitate the extraction of the associated features. MoE-LoRA mechanism enables the model, namely PsyPFN-MoE, to perceive distinct patterns and process them through specialized experts. 

\subsubsection{Extraction of specialization-related features}

To examine whether PsyPFN-MoE is indeed capable of detecting heterogeneous patterns across different inputs, we computed the MoE activation distributions on each subject's decision data. These distributions were then projected into a lower dimensional space using T-SNE, and subsequently grouped in order to observe whether the groups exhibit well-defined clustering patterns. 

Specifically, for a given subject, we compute the normalized activation frequency distribution of each MoE during the PsyPFN-MoE forward propagation of the input data. Because our MoE-LoRA activates the Top2 experts in each forward pass, we calculate the activation distributions for Top2@1 and Top2@2, corresponding to the experts selected based on the rank-1 and rank-2 activation scores $g(x)$. This is for better understanding the router’s decision mechanisms and the load distribution in PsyPFN-MoE. 

We use Top2@1 as an example to describe the computation process of the activation distribution. Suppose that when processing one subject's decision data, a MoE module within PsyPFN-MoE selects its Top2@1 expert from 4 experts with frequencies of 100, 50, 100 and 0 respectively, its normalized activation distribution would thus be $[0.4, 0.2, 0.4, 0.0]$. PsyPFN-MoE comprises 12 transformer layers, with 2 FFNs in each layer augmented by MoE-LoRA, and each MoE module contains 4 experts, which will yield an activation distribution of shape $(24, 4)$ for every subject. This vector will be flattened and reduced to a 2-dimensional representation by T-SNE, then subjected to grouping and visualization.

Based on the structure of the HAB22 dataset, we used 2 grouping criteria to analyze the MoE activation distributions:
\begin{itemize}
    \item Context: The data points were grouped by the context (subset) to which they are affiliated. 
    \item Sign of Gambles: The data points were grouped by the signs of [HA, LA, HB, LB] in the gamble structure. 
\end{itemize}  

\begin{figure}[h]
\centering
\includegraphics[width=1.0\textwidth]{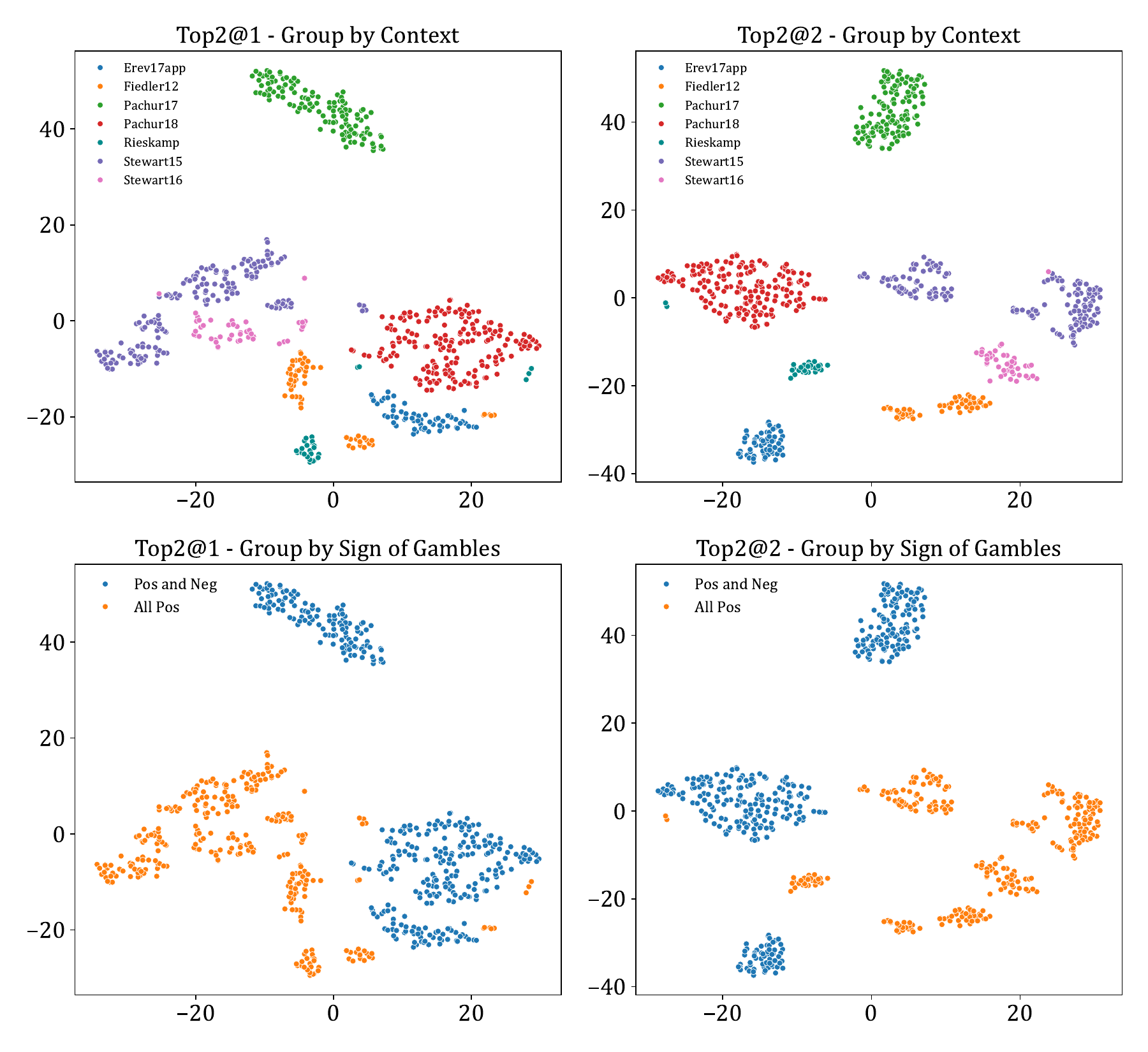}
\caption{\textbf{T-SNE visualization of PsyPFN-MoE expert activations of each subject in HAB22.} We applied the T-SNE algorithm for both Top2@1 and Top2@2 expert activation distributions in the MoE. The resulting scatter plots were grouped according to context type and the sign of gambles.}\label{7_moe_analysis_top1_top2}
\end{figure}

\subsubsection{Visualization of specialization}

Fig.\ref{7_moe_analysis_top1_top2} presents a T-SNE visualization of the expert Top2@1 and Top2@2 activation distributions of 658 subjects in HAB22. In the visualization of contexts, the activations of PsyPFN-MoE under each context were clearly partitioned into clusters. Among them, Pachur17, Rieskamp, and Erev17app exhibited the most distinct clusters, while Stewart15 and Stewart16 showed an inside overlap. This overlap arose because the gambles and choices in Stewart15 and Stewart16 are inherently distributed in close proximity.

As for the analysis based on the sign of gambles, beyond the context-based groups, the entire plot could also form two large clusters: one in which the gamble signs contained both positive and negative values, and another in which all signs were positive. Consistent with the earlier conclusion, this indicates that MoE-LoRA is able to recognize the type of gamble structure and accordingly guide different experts to process it, providing further evidence of the PsyPFN-MoE’s effectiveness.

\subsubsection{Clustering analysis}

From Fig.~\ref{7_moe_analysis_top1_top2}, we observed a notable phenomenon in the figure: the data points of Top2@2 MoE activations clustered more readily than those of Top2@1, with more pronounced separations between groups according to the grouping criteria. This suggests that Top2@2 experts were more sensitive to the subjects’ decision-making data.

To investigate this phenomenon in a more quantitative way, we applied KMeans algotithm to obtain clusters, and evaluated cluster quality using 4 metrics. The unsupervised metric was Silhouette score, while the supervised metrics included Entropy, Normalized Mutual Information (NMI) and Adjusted Rand Index (ARI), with the supervision of the corresponding grouping criteria. Specifically, Entropy was calculated by computing the entropy of the group label distribution within each cluster obtained from KMeans. Among these metrics, lower Entropy and higher values of the other metrics meant better clustering quality.

\begin{table}[h]
\caption{\textbf{Clustering analysis of MoE activation distributions across Top2@1 and Top2@2 experts}}
\label{clustering_analysis}
\begin{tabularx}{\textwidth}{p{2.1cm}>{\centering\arraybackslash}p{1.6cm}>{\centering\arraybackslash}p{2cm}>{\centering\arraybackslash}p{1.8cm}>{\centering\arraybackslash}p{1.5cm}>{\centering\arraybackslash}p{1.5cm}}
\toprule
\textbf{Supervision}                      & \textbf{Rank} & \textbf{Silhouette\allowbreak$(\uparrow)$} & \textbf{Entropy\allowbreak$(\downarrow)$} & \textbf{NMI$(\uparrow)$}   & \textbf{ARI\allowbreak$(\uparrow)$}   \\
\midrule
\multirow{2}{*}{Context}         & Top2@1      & 0.485      & 0.429   & 0.727 & 0.608 \\
                                 & \cellcolor{gray!20}\textbf{Top2@2}      & \cellcolor{gray!20}\textbf{0.613}      & \cellcolor{gray!20}\textbf{0.232}   & \cellcolor{gray!20}\textbf{0.847} & \cellcolor{gray!20}\textbf{0.761} \\ \midrule
\multirow{2}{*}{Sign of gambles} & Top2@1      & 0.485      & 0.635   & 0.077 & 0.104 \\
                                 & \cellcolor{gray!20}\textbf{Top2@2}      & \cellcolor{gray!20}\textbf{0.613}      & \cellcolor{gray!20}\textbf{0.406}   & \cellcolor{gray!20}\textbf{0.409} & \cellcolor{gray!20}\textbf{0.505} \\
\bottomrule
\end{tabularx}
\footnotetext{The cluster number in KMeans for Silhouette score computation was set to 7. For supervised metrics, the cluster number was set to 7 for the context analysis, and 2 for the sign of gambles analysis.}
\end{table}

The detailed analysis was in Tab.~\ref{clustering_analysis}. Across all metrics, the clustering quality of Top2@2 was clearly superior to that of Top2@1, both in terms of its intrinsic clustering capability and its correspondence with the group-based supervision signal. We attributed this to the distinct roles that Top2@1 and Top2@2 played in the prediction process. Top2@1 referred to the expert with the highest score. Such experts tended to be more general, as they frequently handled a wide variety of inputs during training, particularly common patterns or high-frequency samples. Consequently, a single expert could serve multiple loosely related subsets, which led to overlapping activation distributions on the T-SNE visualizations. In contrast, Top2@2 was more dependent on secondary features or boundary conditions of the input. It typically played a supporting role, becoming prominent when Top2@1 could not process the data in sufficient detail. As a result, Top2@2 experts were more likely to specialize in specific data patterns during training, leading to the activation distributions on T-SNE more tightly with input data. In summary, This specialization arose from Top2@2’s sensitivity to fine-grained differences in the input.

From the observations, we can also obtain some insights for the risky decision-making task. To achieve both accurate and interpretable predictions, it is necessary not only to predict the final choice but also to model the cognitive decision-making process of the given subject. One neural network struggles to achieve both simultaneously. In PsyPFN-MoE, the combination of Top2@1 and Top2@2 illustrates a solution: when Top2@1 serves as a more effective predictor of decisions, Top2@2 can function as a specialized detector of decision-making patterns, enhancing interpretability and providing pattern information to the final weighted output. This labor division allows for a certain degree of decoupling between the two roles while maintaining a structurally compact model.

\subsection{Robustness check: benchmarking against BEAST-GB}
\label{apprendix6}

BeastGB~\citep{plonsky2025predicting} is one of the most advanced models in the field of decision-making prediction. It integrates quantitative predictions of BEAST~\citep{erev2017anomalies} with the machine learning algorithms like XGBoost~\citep{chen2016xgboost}. It demonstrates that combining machine learning with behavioral principles can yield high levels of predictive accuracy. However, BEAST, as a population-level predictive theory, provides general predictions but cannot adapt to individual variations in decision-making patterns. Moreover, BEAST requires extensive sampling rounds, in individual-level prediction tasks, calculating BEAST features for each gamble is often highly time-consuming, with computational costs far exceeding those of other models.


Nevertheless, we implemented BEAST-GB to assess the performance upper bound of models that combine machine learning with behavioral features, then compare it with that of PsyPFN. Specifically, we incorporated BEAST’s predictive outputs into the feature set for the XGBoost model training, while keeping all other experimental settings consistent with previous evaluation tasks.
We denote the XGBoost model augmented with BEAST features as BEAST-XGB.

\begin{figure}[!h]
\centering
\includegraphics[width=0.85\textwidth]{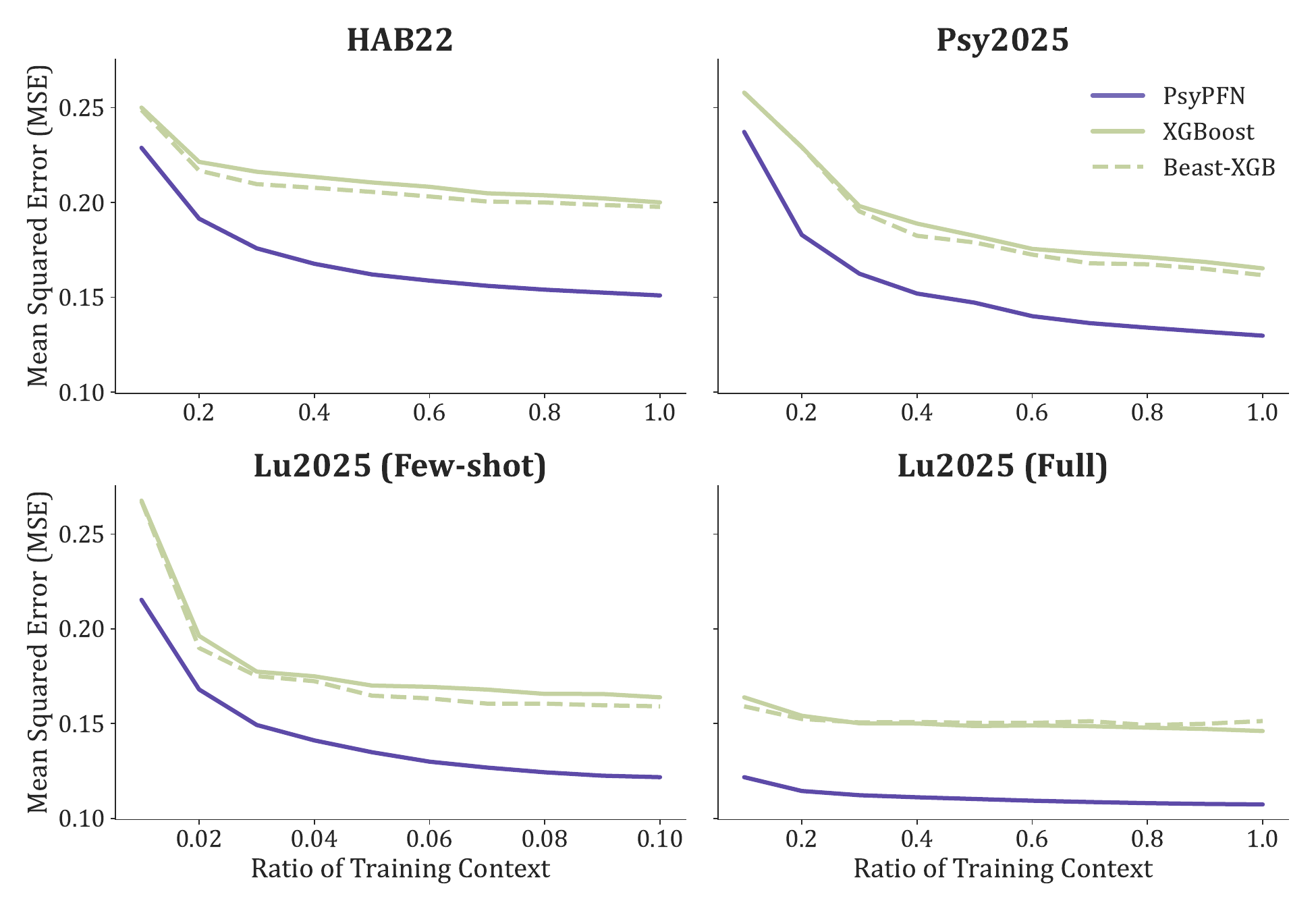}
\caption{\textbf{Evaluation results of PsyPFN, XGBoost and BEAST-XGB on all evaluation datasets.}}\label{11_beastgb_lu2025}
\end{figure}

Fig.~\ref{11_beastgb_lu2025} presents the performance comparison among PsyPFN, XGBoost, and BEAST-XGB models. We found that, the incorporation of BEAST features enabled BEAST-XGB to outperform the original XGBoost in most cases; however, the performance gains were limited, and BEAST-XGB remained inferior to PsyPFN across all training ratios.

\newpage
\section{Supplementary Figures \& Tables}

\begin{figure}[!h]
\centering
\includegraphics[width=0.8\textwidth]{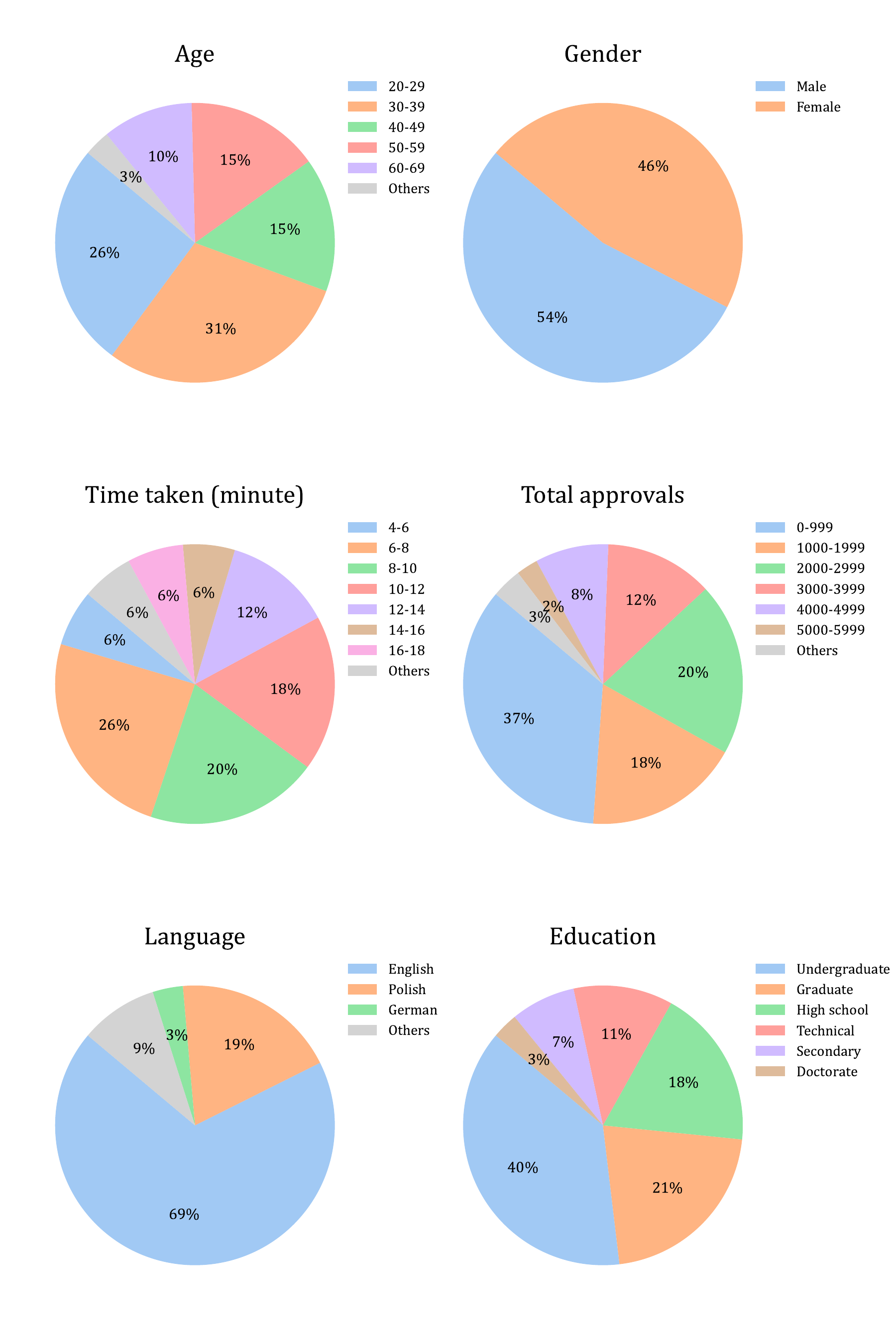}
\caption{\textbf{Demographic information of the Psy2025 dataset.} Categories representing less than 2\% of the total population are aggregated and presented as ``Others" in the charts. In the education pie chart, the ``Technical" category corresponds to Technical and Community Colleges.}\label{psy2025_demographic}
\end{figure}

\renewcommand{\arraystretch}{1.25}
\begin{table}[h]
\centering
\caption{\textbf{Scale comparison of decision-making datasets}}
\begin{tabularx}{\textwidth}{>{\raggedright\arraybackslash}p{3.3cm}>{\centering\arraybackslash}p{1.5cm} >{\centering\arraybackslash}p{1.5cm}>{\centering\arraybackslash}p{1.5cm}>{\centering\arraybackslash}p{3cm}}
\toprule
\textbf{Dataset} & \textbf{Gambles} & \textbf{Subjects} & \textbf{Trials}  & \textbf{Trials per subject}\\
\midrule
HAB22 \citep{he2022wisdom,plonsky2025predicting}   & 1565  & 658 & 63740 & 46-150 \\
Lu2025 \citep{lu2025exploring}  & 1319    & 21  & 19160 &  835-1025  \\

Psy2025          & 5719 & 200 & 10000 & 50 \\
\midrule
\textbf{Synthetic dataset} & \textbf{25028} & \textbf{6000} & \textbf{3412288} & \textbf{300-1723} \\
\bottomrule
\end{tabularx}
\label{Tab_dataset}
\end{table}

\begin{figure}[!h]
\centering
\includegraphics[width=1.0\textwidth]{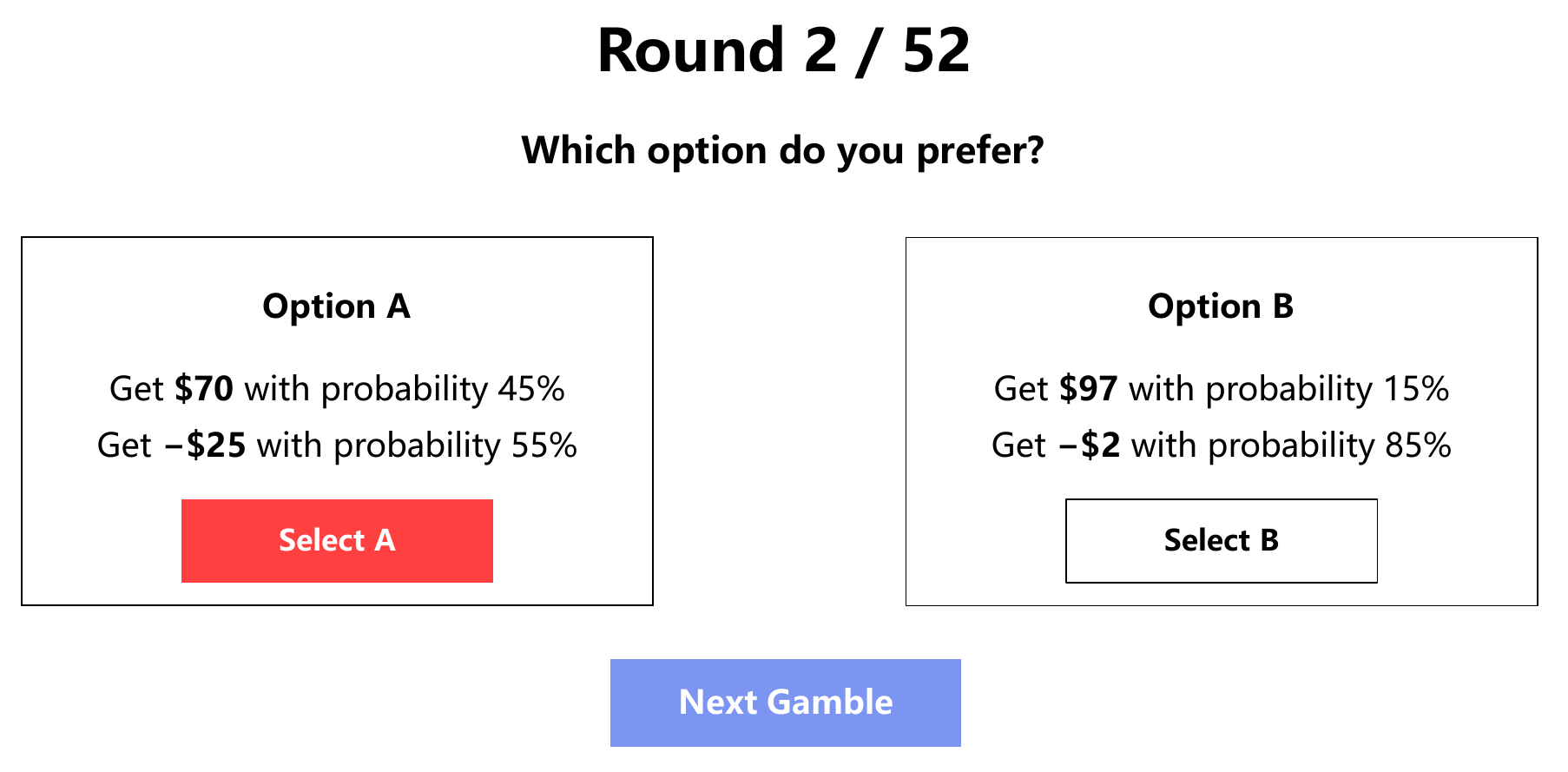}
\caption{\textbf{Experimental interface presented to participants in the human study.}}\label{10_human_study_page}
\end{figure}

\begin{figure}[!h]
\centering
\includegraphics[width=0.8\textwidth]{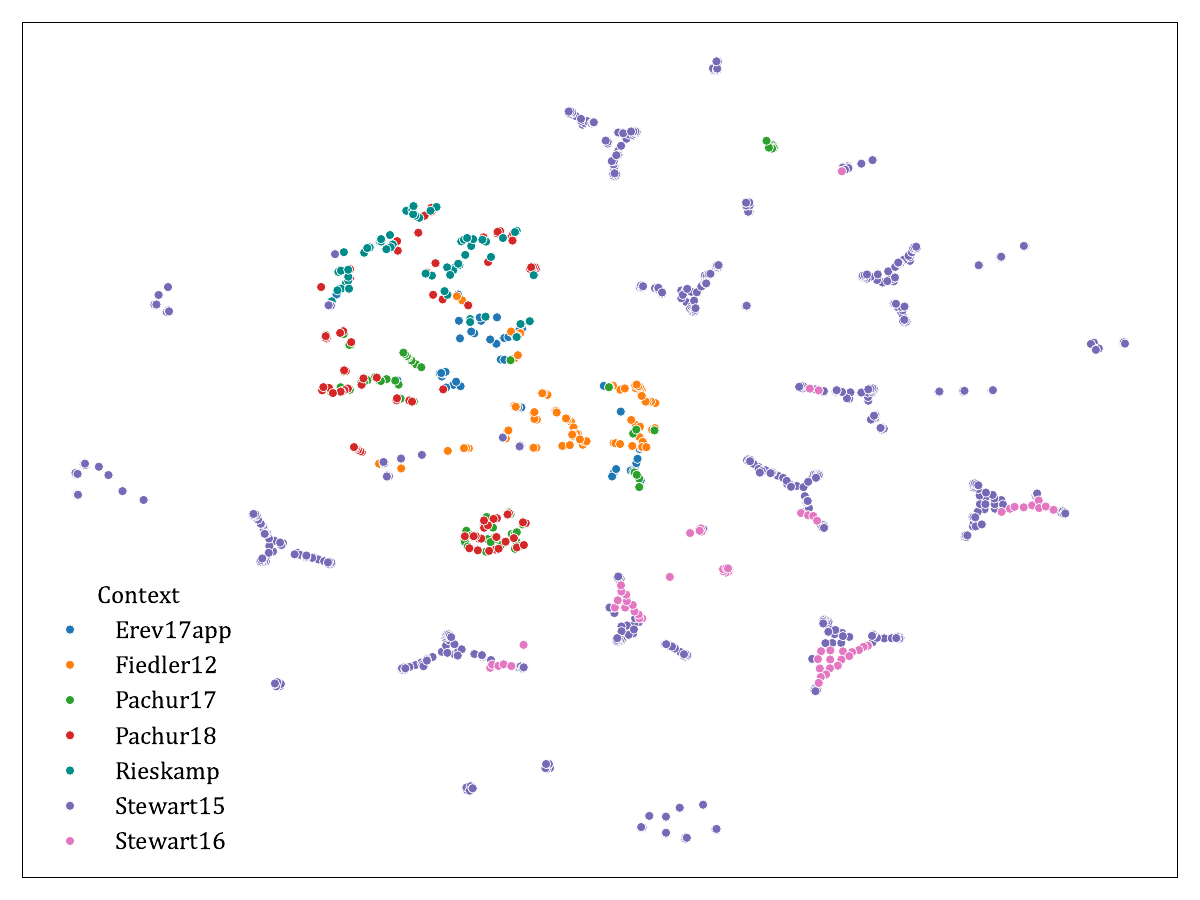}
\caption{\textbf{T-SNE visualization of the distribution of individual gamble sets in HAB22.} The input to the T-SNE algorithm consisted of the [HA, pHA, LA, HB, pHB, LB] vector for each gamble in HAB22. The resulting data points were then grouped by experimental context.}\label{2_hab22_gamble_dist}
\end{figure}


\begin{figure}[!h]
\centering
\includegraphics[width=1.0\textwidth]{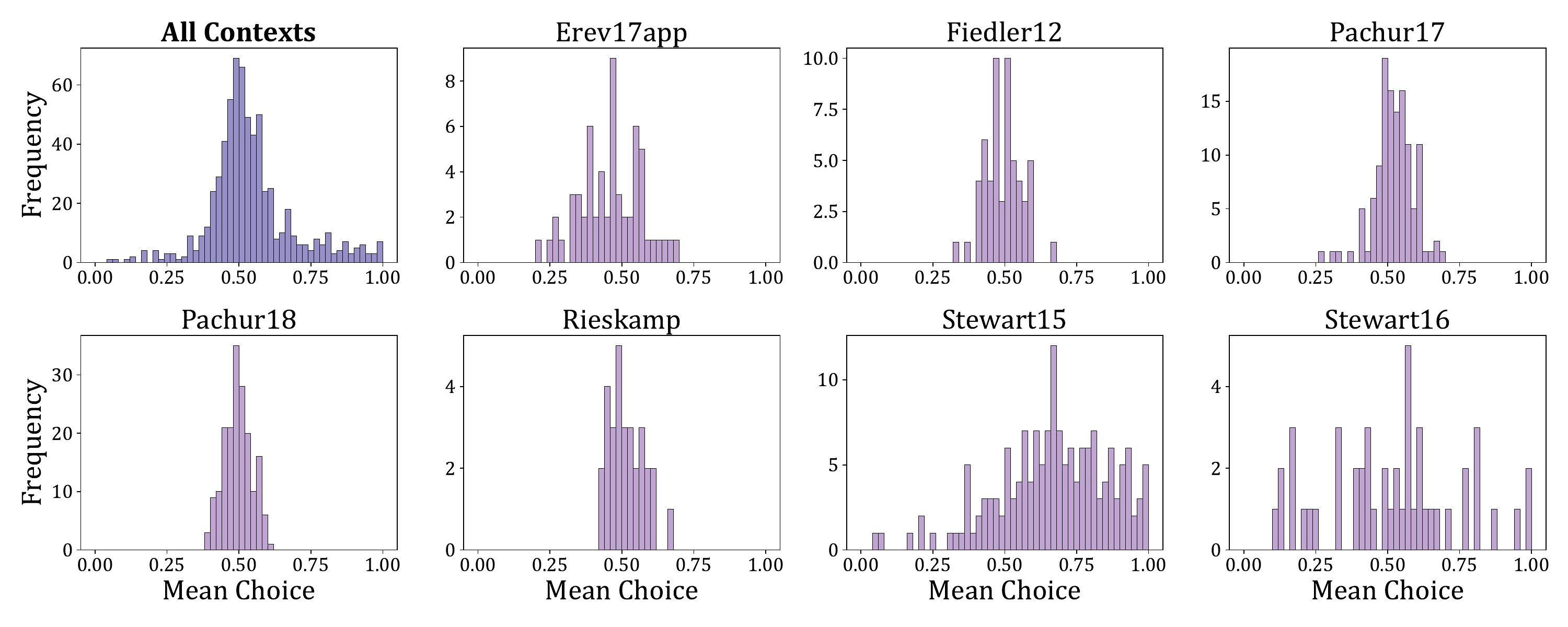}
\caption{\textbf{Distributions of subjects’ mean choices in HAB22.} A distribution skewed to one side suggests that, in that context, subjects tend to favor a particular option (leftward skew corresponds to option A, rightward skew corresponds to option B).}\label{1_hab22_choice_dist}
\end{figure}


\begin{figure}[h]
\centering
\includegraphics[width=1.0\textwidth]{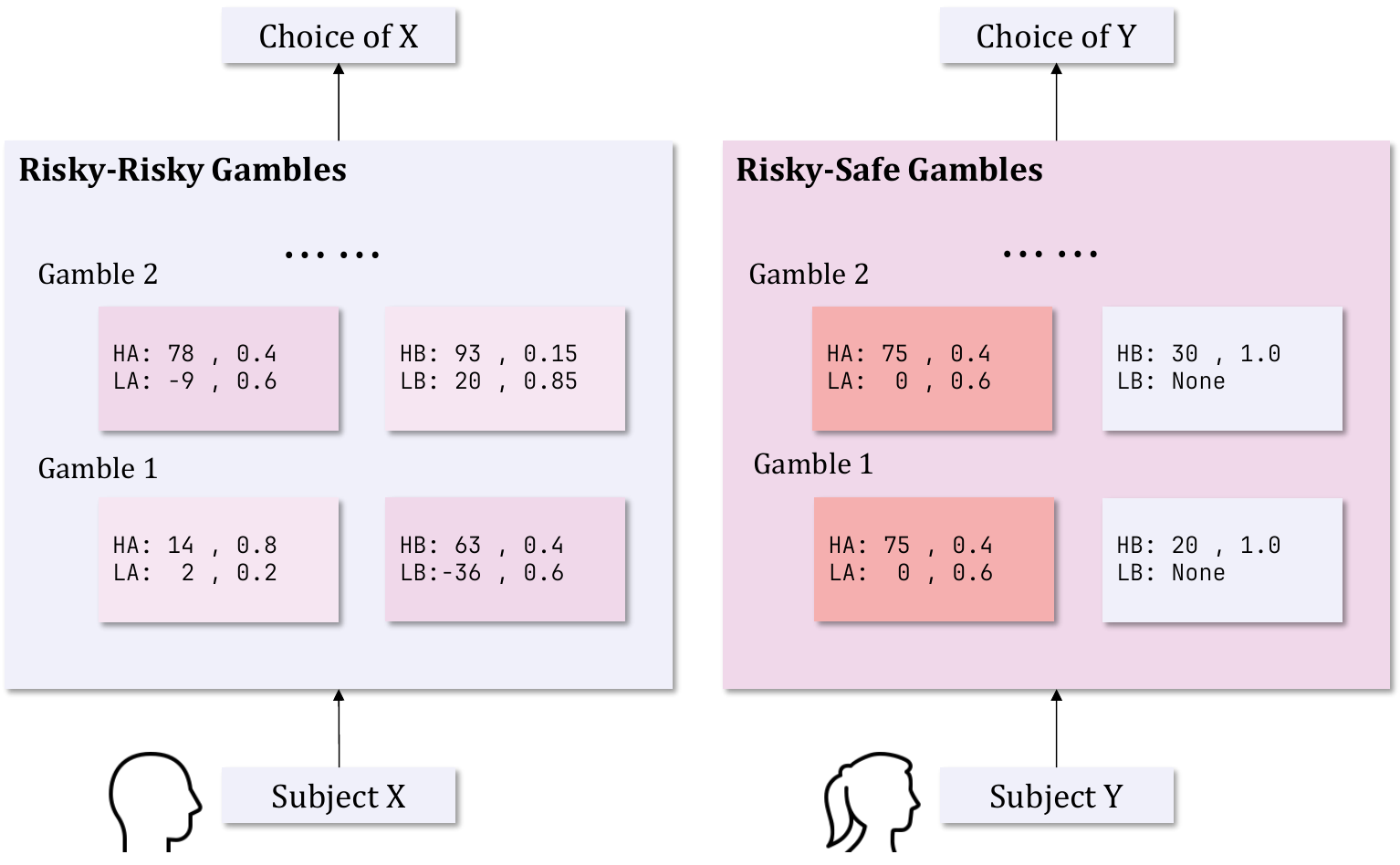}
\caption{\textbf{Diagram of our gamble structures generation.} Two types of gambles were generated: risky-risky gambles and risky-safe gambles. For each option within a gamble, the first number indicates the payoff, and the second number indicates the associated probability.}\label{data_syn}
\end{figure}

\begin{figure}[!h]
\centering
\includegraphics[width=0.8\textwidth]{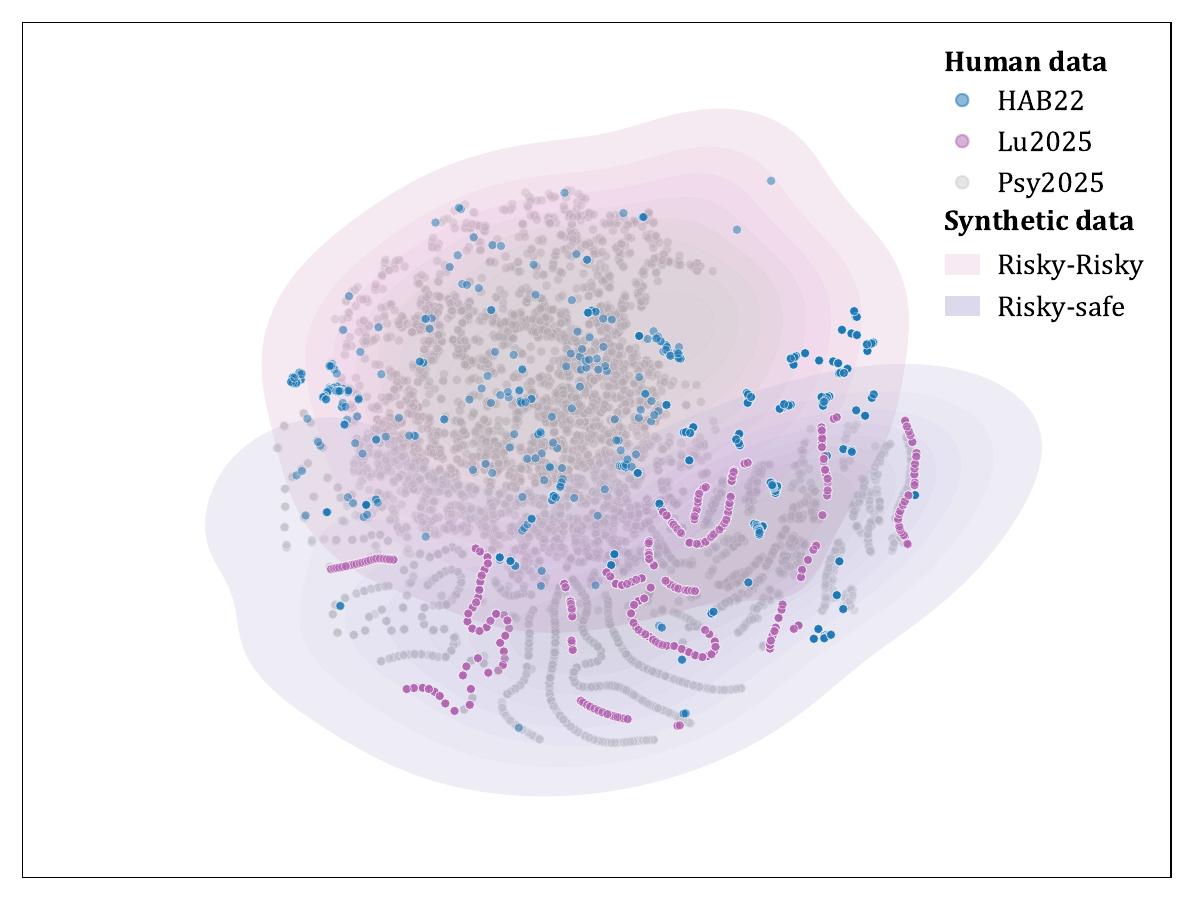}
\caption{\textbf{T-SNE visualization of the distribution of individual gamble sets in our synthetic dataset and 3 human datasets.} }\label{3_gamble_dist}
\end{figure}

\begin{figure}[!t]
\centering
\includegraphics[width=1.0\textwidth]{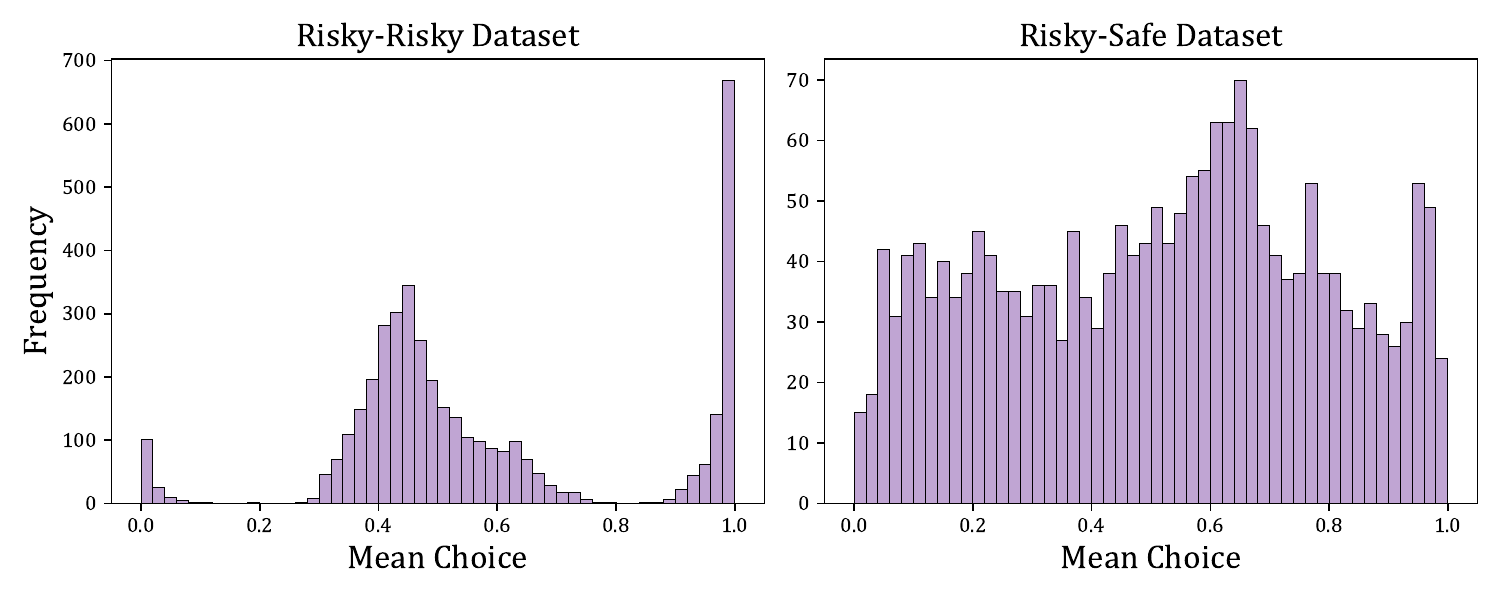}
\caption{\textbf{Distributions of subjects’ mean choices in our synthetic dataset.} 
}\label{3_syn_choice_dist}
\end{figure}

\begin{table}[htbp]
\centering
\caption{\textbf{Abbreviations and their full names of psychological models we used as baselines}}
\begin{tabular}{>{\raggedright\arraybackslash}p{4.5cm} >{\raggedright\arraybackslash}p{8cm}}
\toprule
\textbf{Abbreviated name} & \textbf{Full name} \\
\midrule
CPT~\citep{tversky1992advances} & Cumulative prospect theory \\
CPT-LBW~\citep{lattimore1992influence} & Cumulative prospect theory w/  Lattimore et al.'s weighting \\
CPT-Prelec~\citep{prelec1998probability} & Cumulative prospect theory w/ Prelec's weighting \\
Dual System-LOB~\citep{loewenstein2015modeling} & Dual systems w/ expected utility  evaluation \\
Noisy Retrieval~\citep{viscusi1989prospective} & Prospective reference theory \\
PT-Edit1~\citep{kai1979prospect} & Prospect theory \\
Odd-based SWU~\citep{karmarkar1978subjectively} & Odds-based subjective weighted utility \\
SEU~\citep{edwards1954theory} & Subjective expected utility \\
TAX~\citep{birnbaum2008new} & Transfer of attention exchange \\
Venture~\citep{hogarth1990venture} & Venture theory \\
\bottomrule
\end{tabular}
\footnotetext{Note: The risky decision-making models and their implementations (parameters) were adapted from \citep{he2022wisdom}.}
\label{Tab3}
\end{table}




\newpage